\RequirePackage{fix-cm}
\documentclass{article}
\PassOptionsToPackage{numbers,sort&compress}{natbib}
\usepackage[preprint]{neurips_2026}
\usepackage[T1]{fontenc}
\usepackage[utf8]{inputenc}
\usepackage{amsmath,amssymb,booktabs,graphicx,tabularx,microtype}
\usepackage{xr-hyper}
\usepackage[colorlinks=true,linkcolor=black,citecolor=black,urlcolor=black]{hyperref}
\makeatletter
\IfFileExists{supp.aux}{\externaldocument[supp-]{supp}}{%
\@namedef{r@supp-fig:figS8_environment_diagnostics}{{S1}{7}{}{}{}}
\@namedef{r@supp-fig:fly-mujoco-3d}{{S4}{19}{}{}{}}
\@namedef{r@supp-fig:full_feedback_17}{{S2}{8}{}{}{}}
\@namedef{r@supp-fig:reliability}{{S3}{14}{}{}{}}
\@namedef{r@supp-fig:worm-pillars-3d}{{S5}{20}{}{}{}}
\@namedef{r@supp-sec:baai-real-head-paths}{{5}{15}{}{}{}}
\@namedef{r@supp-sec:baai-sensory-use}{{3}{4}{}{}{}}
\@namedef{r@supp-sec:fish-description-results}{{2}{4}{}{}{}}
\@namedef{r@supp-sec:post-actuator-heldout}{{6}{16}{}{}{}}
\@namedef{r@supp-sec:walking-stage-pairs}{{5}{12}{}{}{}}
\@namedef{r@supp-sec:worm-body-undulation}{{3}{5}{}{}{}}
\@namedef{r@supp-tab:additional-coverage}{{S10}{11}{}{}{}}
\@namedef{r@supp-tab:baai-head-real-errors}{{S15}{15}{}{}{}}
\@namedef{r@supp-tab:canonical-saved}{{S14}{14}{}{}{}}
\@namedef{r@supp-tab:comprehensive-data-sources}{{S9}{11}{}{}{}}
\@namedef{r@supp-tab:environment-full-distributions}{{S2}{2}{}{}{}}
\@namedef{r@supp-tab:environment-window-sensitivity}{{S3}{3}{}{}{}}
\@namedef{r@supp-tab:fish-routes}{{S1}{2}{}{}{}}
\@namedef{r@supp-tab:fly-postactuator-and-perturbations}{{S17}{17}{}{}{}}
\@namedef{r@supp-tab:four-conditions}{{S8}{9}{}{}{}}
\@namedef{r@supp-tab:ji-provider-responses}{{S4}{4}{}{}{}}
\@namedef{r@supp-tab:male-stage-real}{{S11}{12}{}{}{}}
\@namedef{r@supp-tab:reciprocal-all}{{S7}{8}{}{}{}}
\@namedef{r@supp-tab:six-nmj}{{S12}{12}{}{}{}}
\@namedef{r@supp-tab:squared-multifeature-composite}{{S19}{18}{}{}{}}
\@namedef{r@supp-tab:squared-multifeature-permetric}{{S18}{17}{}{}{}}
\@namedef{r@supp-tab:upstream-access}{{S9}{11}{}{}{}}
\@namedef{r@supp-tab:walking-stage-first}{{S13}{13}{}{}{}}
\@namedef{r@supp-tab:water-agar-real-context}{{S6}{6}{}{}{}}
}
\makeatother
\providecommand{\onlymain}[1]{#1}
\providecommand{\onlysupp}[1]{}
\usepackage{url}
\usepackage{caption}
\renewcommand{\floatpagefraction}{0.92}
\title{A trainable world-model environment platform for embodied animal simulation}
\author{Chenxi He \\ University of Cambridge}
\date{}

\begin{document}
\maketitle
\begin{abstract}
Current animal simulators embed environment interaction and sensory physics in simulator-specific modules that are not scalable with empirical data and do not generalize across codebases and physical media. We construct a trainable world model environment platform of six worm, fly, and fish simulators, while freezing the neural circuits and motor controllers of each simulator. The platform can be used as a live solver-stage feedback module connected to a host body integrator, or as a solver-free dynamics engine. By increasing the range of media for which we train, we reduce the 60-s held-out worm rollout speed error by 96\%. We also find that learned operators improve the held-out load prediction error by 42--94\% compared to nearest-neighbor lookup. When coupled to the platform, simulations evaluated against recorded worms and flies in unseen environments reduce multi-trait squared error by up to 89\% and track real animals more closely than unmodified simulators in their native regime. A single operator for tangential contact trained on NeuroMechFly reduces clearance error by 95\% and is zero-shot transferable to the flybody with 34\% lower clearance error. The learned force and sensory models can recover cross-medium neural-knockout contrasts with over 98\% accuracy, and capture a $2.3\times$ wet-granular propulsion speedup with 99.8\% fidelity. Deployed zero-shot in MaleCNS, they drive connectome stumbling reflexes with a tenfold reduction in speed error. When combined with 136-neuron BAAIWorm circuits, solver-free rollouts reduce the planar head-path RMSE compared to recorded N2 worms, while running up to $21.0\times$ faster than coupled finite elements with remote procedure calls.
\end{abstract}

\section{Introduction}

The continuous closed-loop coupling of neural circuits, muscle-body mechanics and environmental physics is the foundation of animal behavior. Even with fixed neuromuscular control, the \emph{Caenorhabditis elegans} undulation will change with fluid viscosity or substrate compliance since resistive loading and proprioceptive stretch feedback jointly determine the wave propagation \citep{metric_fangyen,metric_wen,metric_berri,butler2015_muscle_paper,shen2012_wet_surfaces}. Sensory fields also guide different modalities of navigation, such as chemosensory pirouettes and weathervaning in worms, odor-guided steering in \emph{Drosophila} \citep{bio_pirouette1999,bio_iino2009,bio_gomez2011,siliciano_odor_paper}, and constrain low-dimensional posture repertoires in worms, flies and fish \citep{bio_brown2013,hassinan_devstage_swim_crawl_paper,bio_berman2014,disanto_fish_midlines_paper}. Thus, to attribute an emergent movement phenotype in simulation, one must control the environment as a separate, independent layer while holding neural circuits and biomechanics constant.

No shared, trainable environmental layer exists for current embodied animal simulators. Biophysical and articulated worm simulators such as BAAIWorm, modWorm, Boyle and OpenWorm provide neural circuits and deformable bodies as modular components \citep{baai,modworm,boyle2012,openworm2014,openworm2018,c302,sibernetic}. Various simulators have been developed to model different systems, including adults and larvae of \emph{Drosophila} in NeuroMechFly, flybody, FlyVis and Larvaworld \citep{nmf_original,nmf,flybody,flyvis,larvaworld_behavior}, vertebrate swimmers \citep{tytell2010} and musculoskeletal mammals \citep{opensim2018,myosuite,virtualrodent}. Across these codebases, fluid drag, ground contact and sensory observations stay embedded in prewritten simulator-specific equations. Adjusting scalar parameters inside fixed analytical laws cannot remove structural misspecification as physical and behavioral datasets expand. As different simulators have different force supports, coordinate frames and solver clocks, the current situation is that to simulate different animals in a common environment, each simulator must be rewritten.

Each simulator can only be run in the physical medium that is hard-coded into the simulator's native code. Thus, controlled experiments in different contact and fluid regimes cannot share a common environment layer. Also, while behavior is matched in a native medium, it is unknown if the physical laws of a simulator represent transferable biological mechanisms, as they could be based on environment-specific assumptions and tuned parameters.

Creating a closed-loop environment platform using learned world models poses new dynamical requirements compared to latent policy world models \citep{ha2018recurrent,dreamerv3} and standalone physical surrogates. Graph networks, geometry-informed neural operators and foundation models based on partial differential equations (PDEs) can fit single-step mappings on meshes and continuum fields accurately \citep{method_gns,constraintgns,contactgns,method_operator,method_fno,method_gino,method_poseidon}. While hybrid discretizations and co-simulation embed the learned terms into numerical integrators \citep{learned_discretization,solverintheloop,neuralgcm,cosim}, the live environment of an active simulator is a world model that must be stable for thousands of closed-loop steps. To be stable, it must provide force feedback at internal stages of the host solver, and maintain existing sensorimotor paths and body geometry when predicting motion directly from muscle or joint commands.

We build a trainable world-model environment platform consisting of six different simulation systems for worms, flies and fish (modWorm, Boyle, BAAIWorm, NeuroMechFly/FlyGym, flybody and articulated fish swimmer) (Fig.~\ref{fig:replacement}a). The common GeoTransolver, X-MeshGraphNet and DoMINO backbones are encapsulated in typed physical adapters trained on interactive physical loads, computational fluid dynamics (CFD) flow fields and animal kinematics recordings. With all neural circuits and motor controllers held fixed, we support two types of closed-loop coupling. The first is solver-synchronous feedback substitution, which injects mechanical loads, drag coefficients, or sensory observations directly into the host body integrator. In contrast, in solver-free rollouts, lightweight linear readouts on the frozen world-model backbones are used to advance the environmental loads and intrinsic body coordinates from the muscle activations or joint commands. With the six simulators, the training over a broader range of physical media results in lower rollout errors in unseen regimes and improves the closed-loop movement to be more similar to the recorded worms and flies compared to the native unmodified baselines. The learned operators are compositional over spatial patches and 3D flow fields, zero-shot transferable between simulators of flies, and preserve closed-loop neural-knockout and stumbling-reflex behavior. They can also run up to $21.0\times$ faster than coupled finite-element simulation in solver-free mode.

\section{Results}
\subsection{Architecture of a world-model environment platform}

\begin{figure}[t]\centering\includegraphics[width=0.88\textwidth]{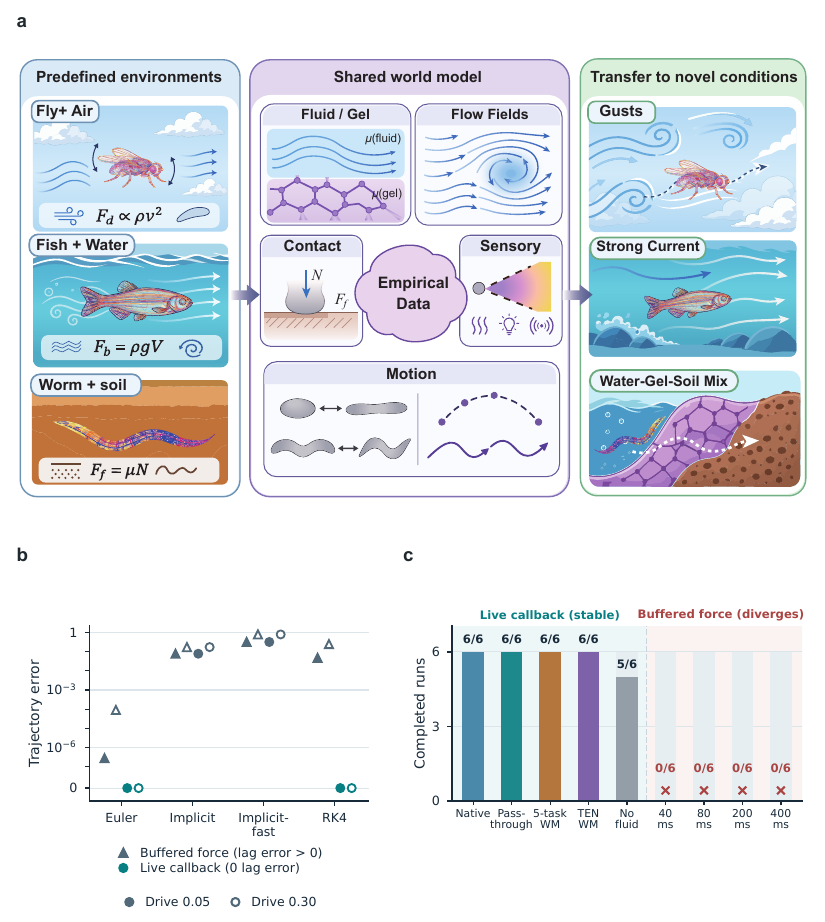}\captionsetup{font=footnotesize,skip=4pt}
\caption{\textbf{From predefined simulator environments to a shared world-model platform with live solver-stage coupling.} \textbf{a}, Left: predefined environments contain aerodynamic drag, buoyancy and substrate friction in separate simulator-specific modules for the fly, fish and worm models. Middle: based on empirical data and simulation, a single multimodal world model learns shared representations for fluid/gel loading, flow fields, contact, sensory cues and motion. Right: the platform is applied to simulate new physical conditions such as gusts, strong currents and mixed water--gel--soil media. \textbf{b}, Trajectory error over 50~ms for four MuJoCo integrators (lower error is better). Integration lag error is introduced by asynchronous buffered forces (triangles), while live solver-stage callbacks achieve zero error on Euler and RK4 (circles) at drive amplitudes 0.05 (filled) and 0.30 (open). \textbf{c}, Completed 2.4-s closed-loop fish swimming runs (higher is better). Native physics, analytical pass-through, 5-task and 10-task (TEN) world models complete 6/6 runs (no fluid, 5/6), while buffering exact forces for 40, 80, 200 or 400~ms diverges in all runs (0/6).}
\label{fig:replacement}
\end{figure}

To replace the prewritten environment of a simulator with a shared world model, the platform learns the physical and biological dynamics of the simulator for different fluid and gel resistances, flow fields, substrate contact forces, sensory fields and animal motion, while preserving the internal control loop of each animal (Fig.~\ref{fig:replacement}a). A typed interface is used to connect the shared backbones to all six simulation systems. This interface specifies the physical quantities, units and coordinate frames without modifying the parameters of the biological simulators. Each environmental module consists of a lightweight task-specific adapter and a multimodal operator backbone, which is trained in four progressive stages (Extended Data Table~\ref{tab:training-designs}). In the single-task initialization stage, new adapters are added to pretrained aerodynamic backbones. In the five-task (5-task) physics adaptation, the shared GeoTransolver, X-MeshGraphNet or DoMINO backbone is jointly trained for worm fluid and gel loading, fly wing aerodynamics, fish hydrodynamics, leg-contact sensing and odor sensing. In the ten-task (TEN) multimodal training, the shared representation is trained on four recorded worm, fly and larval-fish motion datasets and a three-dimensional CFD flow field. Finally, joint-embedding predictive adaptation (JEPA) is an extension of TEN, where we also predict the future representation of recorded-motion batches in addition to all the physical regression tasks.

To close the loop between a learned world model and an active biomechanical loop, live evaluation is required at the internal solver stages. Even if the force law is analytically exact, closed-loop trajectories are corrupted if the force law is decoupled from the integrator substeps (Fig.~\ref{fig:replacement}b). For a 50-ms MuJoCo benchmark using fourth-order Runge--Kutta (RK4) integration, pushing the exact forces into a state-held external buffer leads to a normalized trajectory error of 0.0475, whereas using a live passive-force callback results in zero error \citep{mujoco}. For 2.4-s closed-loop swimming rollouts in the articulated fish, with native prewritten physics, an analytical pass-through control (passing the exact prewritten forces through the platform interface), and both 5-task and 10-task (TEN) world models, all six configurations (6/6) are completed. Exact prewritten forces stored for 40--400~ms refresh times destabilized all runs (0/6 for all four refresh times; Fig.~\ref{fig:replacement}c and Supplementary Table~\ref{supp-tab:fish-routes}). Live callbacks in the 50-ms MuJoCo test exactly replicated the native Euler and RK4 trajectories.

\subsection{Real-animal correspondence and unseen-regime generalization}

\begin{figure}[t]\centering\includegraphics[width=0.84\textwidth]{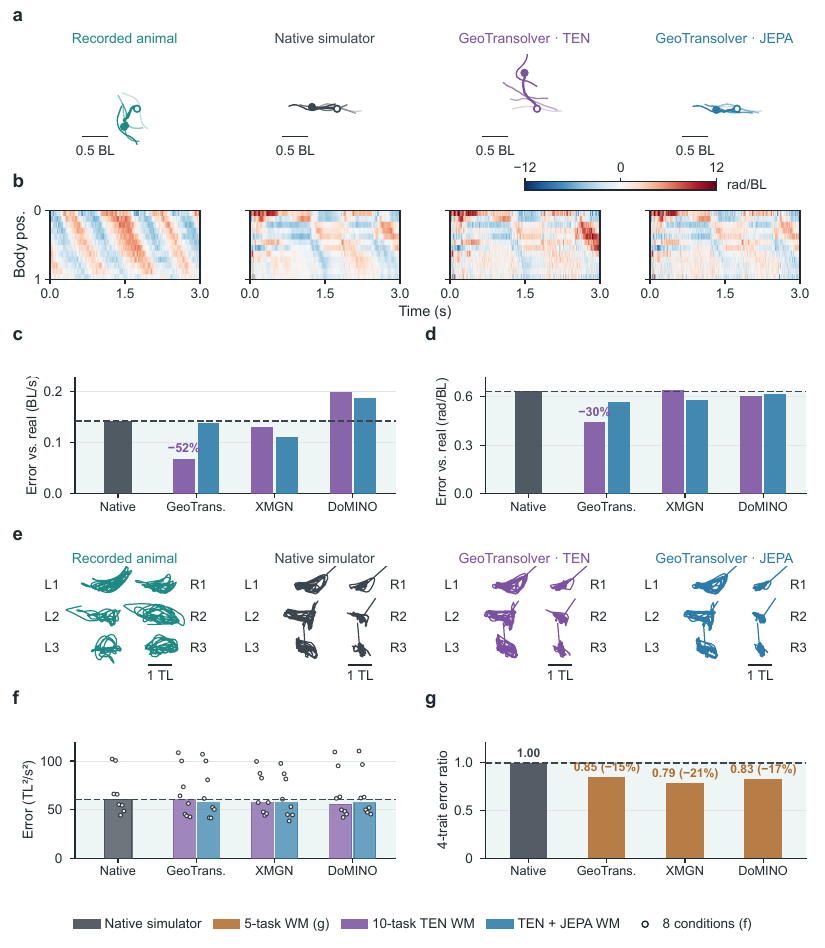}\captionsetup{font=footnotesize,skip=4pt}
\caption{\textbf{Learned mechanical and sensory environments reduce closed-loop discrepancies from recorded worm and fly locomotion.} \textbf{a}, Worm postures and centroid paths over 0--3~s ($1\times$ viscosity / 5\% dextran recordings, 10~mPa\,s) for a recorded animal, native simulator, GeoTransolver TEN and JEPA world models. Posture opacity increases across 0, 1, 2 and 3~s; open and filled circles are the initial and final centroids; scale bars are 0.5~BL. \textbf{b}, Spatiotemporal signed body curvature (0, head; 1, tail; saturated at $\pm12$~rad\,BL$^{-1}$) along the normalized body coordinate for the trajectories in \textbf{a}. \textbf{c,d}, Worm mean speed (\textbf{c}) and mean absolute curvature (\textbf{d}) errors relative to $n=135$ recorded segments with three different initial postures. Below the dashed native baseline is better agreement with the recorded worms; paired bootstrap intervals are shown in Supplementary Section~\ref{supp-sec:worm-body-undulation}. \textbf{e}, Six sagittal foot-to-coxa trajectories over 1~s at 300~Hz (scale bars, 1~TL) for a recorded fly and simulated walking. \textbf{f}, Temporal speed variance error for eight simulation conditions (circles) compared to four recorded flies (26 windows; all six TEN and JEPA models are below the native median). \textbf{g}, Four-trait mean squared real-fly discrepancy ratio ($\overline{R}^{(2)}$ of speed variance, fore--aft excursion, stance fraction and tripod index; values below $1.0$ are better than the native simulator; Extended Data Table~\ref{tab:cross-species-squared}).}
\label{fig:realbehavior}
\end{figure}

Using a learned world-model environment instead of prewritten drag, finite-element traction, or sensory formulas brings closed-loop movement closer to recorded wild-type animals across species (Fig.~\ref{fig:realbehavior}). For modWorm compared to the Open Worm Movement Database (OWMD) recordings, the GeoTransolver TEN reduces the median real-animal discrepancy in mean speed by 38\% ($0.138\to0.085$ body lengths per second, BL\,s$^{-1}$) and by 84\% in mean absolute curvature ($1.77\to0.27$~rad\,BL$^{-1}$). In comparison to aqueous 5\% dextran recordings ($10$~mPa\,s, $n=135$ segments) \citep{ji}, the TEN reduces the paired three-second speed and curvature differences by 0.114~BL\,s$^{-1}$ and 0.193~rad\,BL$^{-1}$ while preserving the anterior-to-posterior curvature wave and the tighter end-point bending excursion (Fig.~\ref{fig:realbehavior}a--d, Extended Data Fig.~\ref{fig:figS_detail_fig3_worm_behavior} and Supplementary Section~\ref{supp-sec:worm-body-undulation}). In a three-dimensional finite-element worm simulation scored against tracked wild-type N2 head paths for 1.4~s (64 windows across eight worms), coupling a TEN surface-loading head to 136-neuron BAAIWorm reduces the median lateral excursion error by 28\% ($0.0656\to0.0472$~BL) and the planar head-path RMSE ($0.784\to0.750$~BL) compared to the native finite elements. The coupled model achieves a mean squared baseline-anchored ratio of $\overline{R}^{(2)}=0.885<1$ compared to $1.0\times$ native finite elements (Extended Data Table~\ref{tab:cross-species-squared}, Extended Data Fig.~\ref{fig:baai-real-head-paths} and Table~\ref{supp-tab:baai-head-real-errors}). In FlyGym walking, the sensory world-model substitution maintains a mean squared ratio of less than unity for all three operator backbones (mean squared ratio $\overline{R}^{(2)}=0.791$--$0.853$ over 0.5--1.5~s) \citep{pratt,deangelis_fly_walk_paper}. DoMINO reduces the temporal speed variance error by 22\% ($43.8\to34.3$ squared thorax lengths per second squared, TL$^2$\,s$^{-2}$) and odor substitution improves the speed variance match for a given ground contact (Fig.~\ref{fig:realbehavior}e--g, Extended Data Fig.~\ref{fig:figS_detail_fig4_walking_behavior} and Supplementary Table~\ref{supp-tab:walking-stage-first}).

Conditioned on continuous medium parameters, the platform predicts closed-loop behavior in physical regimes omitted from training (Extended Data Fig.~\ref{fig:environmentalresponse} and Extended Data Table~\ref{tab:environment-distributions}). We trained the worm resistive head at viscosity multipliers $\{0.1, 1, 10, 100\}$ and tested closed-loop rollouts at baseline $1\times$ viscosity (5\% dextran, $10$~mPa\,s, $n=135$) and unseen $12\times$ viscosity (17\% dextran, $120$~mPa\,s, $n=102$) \citep{ji}. For each discrepancy $D_{e,k}$ and squared discrepancy $D_{e,k}^{(2)}$, we normalize by the discrepancy of the unmodified simulator in the native $1\times$ baseline ($R_{e,k}=D_{e,k}/D_{0,k}^H$ and $R_{e,k}^{(2)}=D_{e,k}^{(2)}/D_{0,k}^{H,(2)}$). A value less than one indicates better agreement with the real animal compared to the unmodified simulator in the baseline medium.

On three-second speed, GeoTransolver TEN outperforms the native baseline at $1\times$ viscosity, while JEPA outperforms the native baseline at $12\times$ viscosity. For $1\times$ viscosity, GeoTransolver TEN reduces the three-second speed Wasserstein-1 ($W_1$) distance by more than half from 0.169 to 0.0738~BL\,s$^{-1}$ ($R_{0,\text{speed}}=0.486$, $R_{0,\text{speed}}^{(2)}=0.236$, 0.995 interval coverage). In the unseen $12\times$ viscosity, the native prewritten drag degrades to 0.251~BL\,s$^{-1}$. GeoTransolver JEPA reduces speed $W_1$ to 0.114~BL\,s$^{-1}$ ($R_{e,\text{speed}}=0.739<1$, $R_{e,\text{speed}}^{(2)}=0.546<1$, 0.993 coverage) and achieves a seven-trait variance-standardized squared ratio of $Z_e^{(2)}=0.858<1$ over the entire recording time ($0.308$ versus $0.268$~BL\,s$^{-1}$ recorded; Extended Data Table~\ref{tab:cross-species-squared} and Supplementary Table~\ref{supp-tab:environment-full-distributions}). The addition of the JEPA latent prediction increases inter-trajectory variance retention more than four times that of the output regression ($0.339$ versus $0.0798$) and reproduces the recorded viscosity-induced deepening of body curvature for all three initial postures ($1.985\to2.145$~rad\,BL$^{-1}$; native drag reverses direction from $1.947$ to $1.878$~rad\,BL$^{-1}$; Extended Data Fig.~\ref{fig:environmentalresponse}c,d). The direction of the recorded shifts in forward displacement, temporal speed variance and monotonic curvature scaling for 10, 120 and $5,400$~mPa\,s ($1.805\to1.843\to2.080$~rad\,BL$^{-1}$; Supplementary Table~\ref{supp-tab:ji-provider-responses}) are also matched by the JEPA.

\subsection{Closed-loop neural circuit perturbations and sensory gating}

\begin{figure}[t]\centering\includegraphics[width=0.88\textwidth]{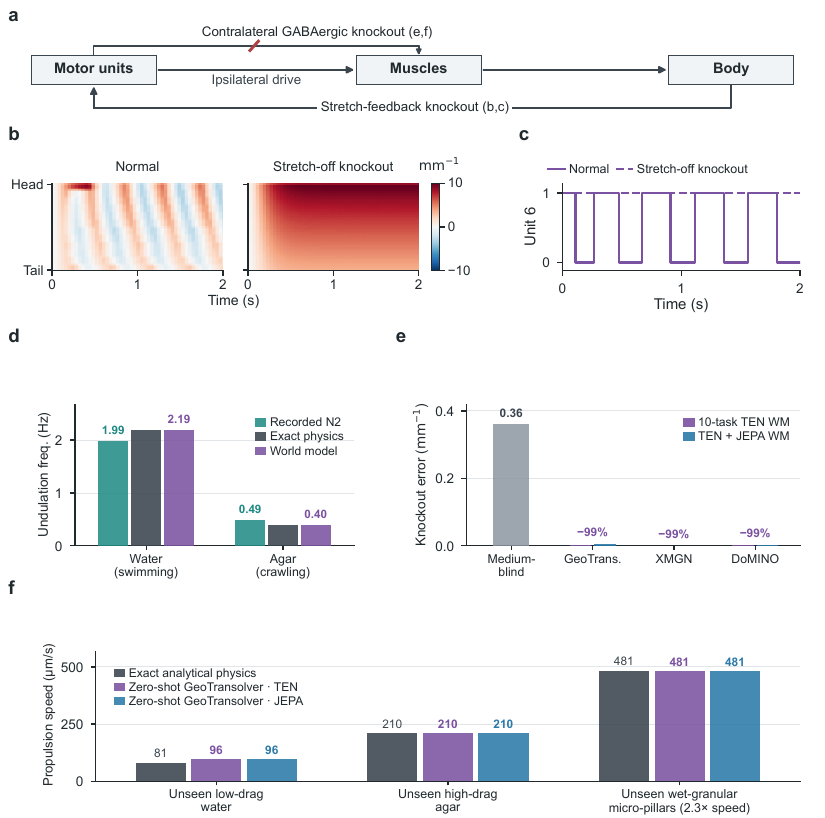}\captionsetup{font=footnotesize,skip=4pt}
\caption{\textbf{Closed-loop neural circuit knockouts, water-to-agar gait switching and zero-shot wet-granular propulsion on the world-model platform.} \textbf{a}, Neuromuscular motor-unit, muscle ($\tau_m=100$~ms) and body loop in the Boyle worm model, highlighting proprioceptive stretch-feedback knockout (\textbf{b,c}) and contralateral GABAergic knockout (\textbf{e,f}). \textbf{b,c}, Spatiotemporal signed curvature ($\pm10$~mm$^{-1}$, \textbf{b}) and dorsal motor-unit~6 state (\textbf{c}) in water with normal proprioception or stretch-off knockout (0--2~s). \textbf{d}, Intact undulation frequency during water swimming and agar crawling alongside published wild-type N2 recordings \citep{shen2012_wet_surfaces} and exact analytical physics (Supplementary Table~\ref{supp-tab:water-agar-real-context}). \textbf{e}, Cross-medium GABAergic circuit-knockout contrast error relative to exact analytical physics for a medium-blind baseline ($0.360$~mm$^{-1}$ error) and all six GeoTransolver, X-MeshGraphNet and DoMINO TEN and JEPA world models (lower is better, $98.2\%$--$99.9\%$ match; Supplementary Table~\ref{supp-tab:six-nmj}). \textbf{f}, Zero-shot forward propulsion speed on unseen low-drag water, unseen high-drag agar and unseen spatially heterogeneous wet-granular micro-pillars for exact analytical physics compared to dynamic 48-segment force heads on frozen GeoTransolver TEN and JEPA backbones ($99.8\%$--$99.9\%$ match on agar and micro-pillars; Supplementary Table~\ref{supp-tab:water-agar-real-context}).}
\label{fig:neuralapplication}
\end{figure}

By keeping neural circuits constant and changing the learned environmental laws, we isolate the response of neuromuscular dynamics to the physical medium in the closed loop (Fig.~\ref{fig:neuralapplication}). In the Boyle worm simulator (twelve bistable motor units, proprioceptive stretch feedback, $\tau_m=100$~ms muscle relaxation, and a 49-node inextensible body) \citep{boyle2012}, the learned drag matches the $4\times$ reduction in the frequency of undulations between fast water swimming ($2.19$~Hz simulated versus $1.99$~Hz recorded for wild-type N2 worms) and slow agar crawling ($0.40$~Hz versus $0.49$~Hz recorded) \citep{shen2012_wet_surfaces}. Traveling waves are extinguished by silencing stretch feedback in the same model (Fig.~\ref{fig:neuralapplication}a--d and Supplementary Table~\ref{supp-tab:water-agar-real-context}). Removing contralateral GABAergic neuromuscular inhibition interacts strongly with the medium via a timescale competition between muscle relaxation and undulation period: RMS curvature increases in water ($+0.050$~mm$^{-1}$) but decreases on agar ($-0.310$~mm$^{-1}$; cross-medium contrast $-0.360$~mm$^{-1}$). A medium-blind baseline would miss the $0.360$~mm$^{-1}$ circuit-by-medium contrast. All six static operators from GeoTransolver, X-MeshGraphNet, and DoMINO (TEN and JEPA) match the exact analytical circuit-by-medium contrast within $0.0002$--$0.0065$~mm$^{-1}$ ($98.2\%$--$99.9\%$ accuracy; Fig.~\ref{fig:neuralapplication}e and Supplementary Table~\ref{supp-tab:six-nmj}).

GeoTransolver drag operators trained on uniform or log-spaced media retain all 22 cross-medium circuit-knockout contrasts and motor-unit switching shifts within 2\% of exact analytical drag across six unseen swimming and crawling viscosities (Fig.~\ref{fig:neuralapplication}f, Supplementary Section~\ref{supp-sec:post-actuator-heldout} and Table~\ref{supp-tab:six-nmj}). Dynamic 48-segment force readouts on frozen GeoTransolver TEN and JEPA backbones, calibrated on three intermediate uniform fluids, generalize zero-shot to unseen water, unseen agar ($209.8$ and $210.0$ versus $209.8\,\mu$m\,s$^{-1}$ exact) and a spatially patterned wet-granular micro-pillar array \citep{park2008_granular}. On the unseen micro-pillar array, both world model heads predict the $2.3\times$ granular propulsion speed-up ($480.7$ versus $481.5\,\mu$m\,s$^{-1}$ exact, $99.8\%$ fidelity) and are accurate to $0.0033$~mm$^{-1}$ of the exact neural-knockout curvature shifts (Fig.~\ref{fig:neuralapplication}f, Supplementary Fig.~\ref{supp-fig:worm-pillars-3d} and Supplementary Table~\ref{supp-tab:water-agar-real-context}).

\begin{figure}[t]\centering\includegraphics[width=0.84\textwidth]{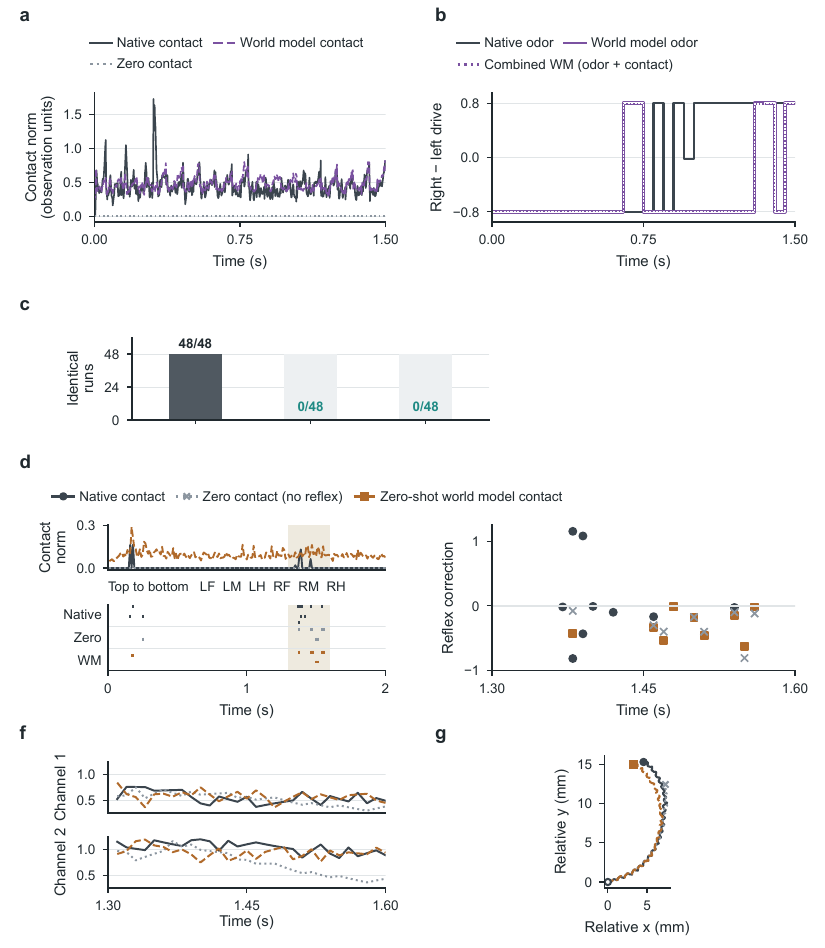}\captionsetup{font=footnotesize,skip=4pt}
\caption{\textbf{Circuit operating regime governs recruitment of learned odor and mechanosensory contact observations.} \textbf{a,b}, Leg-contact observation norm (\textbf{a}) and right-minus-left descending turning drive (\textbf{b}; odor and combined world-model drives coincide at 700/750 steps) during sensory-guided FlyGym walking under GeoTransolver TEN for native, learned-contact, learned-odor and combined world-model sensory substitution. \textbf{c}, Runs matching the zero-contact baseline in walking trajectories and descending commands across six models and eight conditions (48/48 silent under contact-only substitution versus 0/48 when odor is substituted). \textbf{d--g}, Zero-shot application of 5-task GeoTransolver contact observations to a stumbling-reflex regime in the connectome-constrained MaleCNS fly model (friction multiplier 0.5, 10-ms updates over 2~s) for native contact (charcoal), zero contact (gray) and world-model contact (brown): \textbf{d}, mean contact norm for 18 leg sites (top) and reflex-event raster ordered LF, LM, LH, RF, RM, RH (bottom); \textbf{e}, signed amplitudes of leg reflexes and \textbf{f}, decoded neural command channels 1 and 2 for the shaded 1.30--1.60-s interval; \textbf{g}, 2-s planar walking paths ($10\times$ reduced speed error compared to zero contact).}
\label{fig:feedbackuse}
\end{figure}

Single channel sensory perturbations show that the active behavioral state of a neural circuit determines whether a learned sensory stream will change the movement (Fig.~\ref{fig:feedbackuse}). In a constant physical fluid, providing the true, permuted or fixed fluid descriptors to a learned fish world model changes the actions of the controller and the swimming path (Supplementary Section~\ref{supp-sec:fish-description-results}). In FlyGym, permuted learned odor plumes redirect descending turning drives with constant ground contact (Fig.~\ref{fig:feedbackuse}a,b). In BAAIWorm, swapping chemosensory concentration profiles changes neural, muscle and 3D body trajectories for all eight sensory protocols but leaves unperturbed controls unchanged (Supplementary Section~\ref{supp-sec:baai-sensory-use}). In steady odor-guided FlyGym walking, changing only leg-contact inputs results in identical descending commands and walking trajectories to the zero-contact baseline for all 48 model--condition pairs due to the gating out of redundant mechanosensory input by steady odor-guided walking. Odor or combined world-model sensing, however, steers all 48/48 runs (Fig.~\ref{fig:feedbackuse}c). The same 5-task GeoTransolver contact model, when zero-shot deployed in the stumbling-reflex regime of the connectome-constrained MaleCNS fly model, triggers leg-stumbling corrections, neural commands and steering (Fig.~\ref{fig:feedbackuse}d--g). The two-second mean-speed error reduces tenfold compared to zero contact ($0.267$ versus $2.675$~mm\,s$^{-1}$) and all 432 factorial evaluation runs are completed successfully (Supplementary Table~\ref{supp-tab:male-stage-real}).

\subsection{Platform scaling, composition and zero-shot cross-simulator transfer}

\begin{figure}[t]\centering\captionsetup{font=footnotesize,skip=4pt}\includegraphics[width=0.86\textwidth]{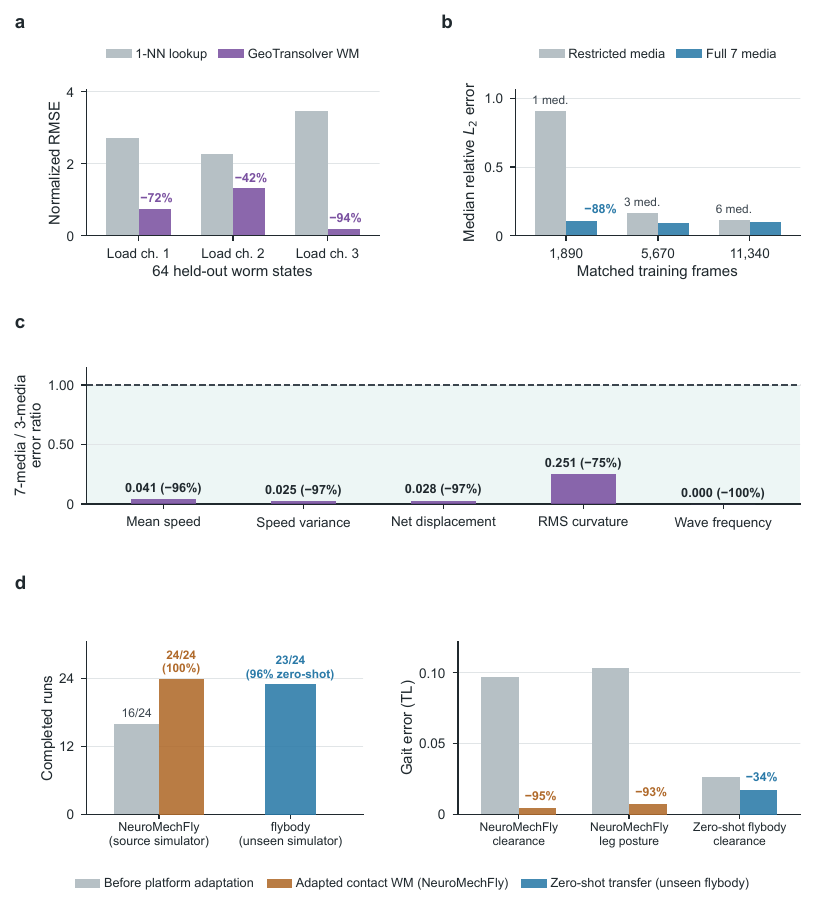}
\caption{\textbf{Platform generalization beyond training-set lookup, medium-coverage scaling and zero-shot cross-simulator transfer.} \textbf{a}, Channel-normalized RMSE on 64 held-out worm states between GeoTransolver (purple) and exact whole-frame nearest-neighbor (1-NN) lookup of all 4,320 training frames (gray; lower is better; Supplementary Table~\ref{supp-tab:four-conditions}). \textbf{b}, Held-out median relative $L_2$ force error for restricted medium coverage (one, three or six media, gray) compared to full seven-medium coverage (blue) at matched budgets of 1,890, 5,670 and 11,340 frames (lower is better). \textbf{c}, Ratio of seven-media versus three-media closed-loop discrepancy from native drag on five kinematic traits for a 60-s Boyle worm rollout on an unseen agar-like medium (values below $1.0$ are better than the three-media baseline; Supplementary Table~\ref{supp-tab:four-conditions}). \textbf{d}, Zero-shot cross-simulator contact transfer from NeuroMechFly to unseen flybody: closed-loop rollout completion out of 24 configurations (left, higher is better) and median body-clearance and leg-posture errors in thorax lengths before and after platform adaptation (right, lower is better; Supplementary Table~\ref{supp-tab:reciprocal-all}).}
\label{fig:reusecomposition}
\end{figure}

On 64 held-out worm states, GeoTransolver reduces the channel-normalized RMSE by 42--94\% compared to the exact whole-frame 1-NN lookup of all 4,320 training frames ($0.750$, $1.320$ and $0.202$ versus $2.718$, $2.260$ and $3.472$; Fig.~\ref{fig:reusecomposition}a and Supplementary Table~\ref{supp-tab:four-conditions}). The relative error of the held-out fly aerodynamic force is bounded by $0.0986$--$0.1079$ for single-factor shifts and increases to $0.2246$ for a combined $10\times$ air-density and $10\times$ viscosity scaling (Supplementary Table~\ref{supp-tab:four-conditions}). In a controlled rigid-body benchmark with a fixed budget of 1,890 training frames, increasing the support from one to seven media reduces the median relative $L_2$ error on held-out data by 88\% ($0.906\to0.107$; Fig.~\ref{fig:reusecomposition}b and Supplementary Table~\ref{supp-tab:fish-routes}). In a 60-s closed-loop Boyle rollout on an unseen agar-like viscoelastic medium, increasing the number of training media in the GeoTransolver TEN from three to seven reduces the speed error by 96\% ($18.40\to0.76\,\mu$m\,s$^{-1}$) and reduces the error by 75--100\% in the speed variance, displacement, curvature and wave frequency (Fig.~\ref{fig:reusecomposition}c and Supplementary Table~\ref{supp-tab:four-conditions}). Platform heads also compose without editing animal solvers. Spatial viscosity patches and mid-rollout viscosity switches at 1.0~s directly carry over to worm bending and turning wave dynamics (Supplementary Figs.~\ref{supp-fig:figS8_environment_diagnostics} and~\ref{supp-fig:full_feedback_17}). Finally, cascading a learned CFD flow-field head to a learned hydrodynamic-load head completes all 30/30 closed-loop 2.4-s fish swimming runs and modulates the actions of the controller under longitudinal flow projection (Extended Data Fig.~\ref{fig:composition}).

To test cross-simulator transfer, we adapted one X-MeshGraphNet tangential contact operator to NeuroMechFly and used it unchanged in flybody (Fig.~\ref{fig:reusecomposition}d). Adaptation to NeuroMechFly increases the number of closed-loop completed configurations from 16/24 to 24/24 (100\%) and reduces body clearance error by 95\% ($0.0968\to0.0044$~TL) and leg posture amplitude error by 93\% ($0.1037\to0.0071$). The same contact operator completes 23/24 closed-loop configurations (96\%) in flybody without target-body retraining, and reduces the flybody clearance error by 34\% ($0.0261\to0.0173$~TL). Each simulator retains its own morphology, actuator drives, and normal contact solver throughout \citep{nmf,flybody} (Fig.~\ref{fig:reusecomposition}d and Supplementary Table~\ref{supp-tab:reciprocal-all}).

\subsection{Solver-free platform execution across species}

\begin{figure}[t]\centering\includegraphics[width=0.71\textwidth]{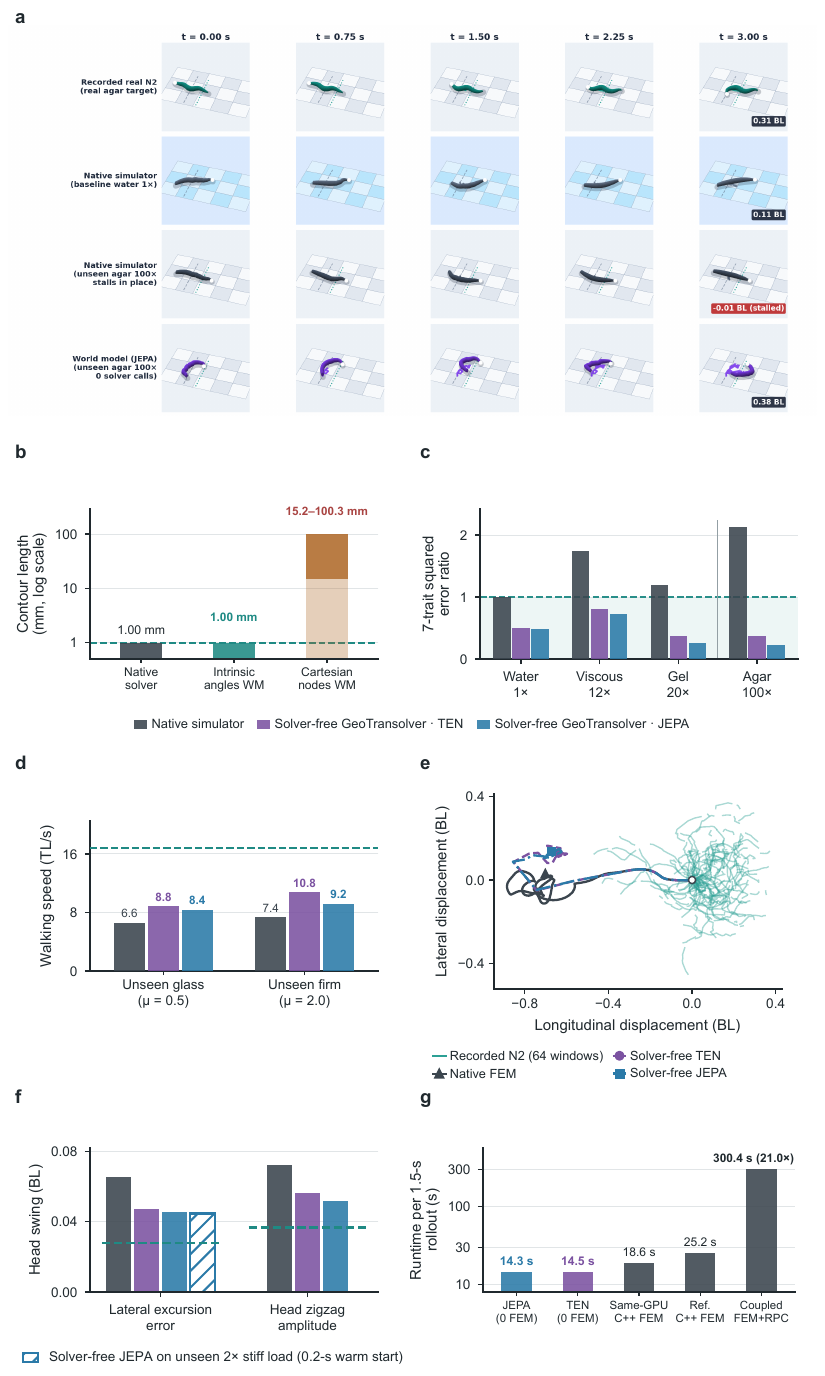}\captionsetup{font=footnotesize,skip=4pt}
\caption{\textbf{Solver-free world-model rollouts advance loads and intrinsic body motion across unseen media with up to $21\times$ speedup.} \textbf{a}, Three-dimensional soft-body \emph{C.~elegans} filmstrip over 3.0~s for a recorded wild-type N2 worm on agar (0.31~BL, teal dotted target line), native modWorm in baseline water ($1\times$, 0.11~BL), native modWorm stalling on unseen agar ($100\times$, $-0.01$~BL) and solver-free GeoTransolver JEPA on unseen agar (0.38~BL with zero body-integrator calls and deep agar bending). \textbf{b}, Boyle body contour length over 10~s relative to the true 1.00~mm body length (dashed line). Intrinsic segment angles conserve 1.00~mm, whereas unconstrained 49-node Cartesian prediction stretches to 15.2--100.3~mm across 24 rollouts. \textbf{c}, Seven-trait mean squared baseline-anchored discrepancy ratios ($\overline{R}_e^{(2)}$; values below $1.0$ beat the native $1\times$ baseline) in modWorm across held-out water ($1\times$), viscous fluid ($12\times$), viscoelastic gel ($20\times$; 0.3-s warm start, Ji recordings) and agar ($100\times$; 10-ms warm start, OWMD recordings; Extended Data Table~\ref{tab:cross-species-squared}). \textbf{d}, Walking speed over 0.5--1.5~s on unseen smooth glass ($\mu=0.5$) and firm ground ($\mu=2.0$) for native MuJoCo versus solver-free GeoTransolver TEN and JEPA (one 5-ms warm-start step, zero subsequent MuJoCo calls) against recorded \emph{Drosophila} ($16.85$~TL\,s$^{-1}$, $n=4$, dashed target line; higher toward line is better; 3D MuJoCo filmstrip in Supplementary Fig.~\ref{supp-fig:fly-mujoco-3d}). \textbf{e}, Recorded wild-type N2 (64 windows) and 136-neuron BAAIWorm head paths (native FEM, solver-free TEN and JEPA; 0.1-s warm start, zero subsequent FEM calls) over 0--1.4~s. \textbf{f}, Paired lateral-excursion errors and head zigzag amplitudes with respect to recorded N2 benchmarks (dashed target lines: 0.0281~BL and 0.0368~BL; closer to the line is better; hatched column: solver-free JEPA on unseen $2\times$ stiff load with 0.2-s warm start). \textbf{g}, Execution runtime per 1.5-s BAAIWorm rollout (faster is better). One-step JEPA (14.3~s) is $1.30\times$, $1.76\times$ and $21.0\times$ faster than same-GPU C++ FEM (18.6~s), reference C++ FEM (25.2~s) and coupled FEM+RPC (300.4~s; Extended Data Table~\ref{tab:post-actuator-rollouts}).}
\label{fig:postactuator}
\end{figure}

Solver-free execution advances both environmental loads and body kinematics directly from neural or actuator commands with zero physics-solver calls after initialization (Fig.~\ref{fig:postactuator}, Extended Data Tables~\ref{tab:cross-species-squared} and~\ref{tab:post-actuator-rollouts}, and Supplementary Section~\ref{supp-sec:post-actuator-heldout}). Lightweight linear ridge readouts on frozen GeoTransolver TEN and JEPA backbones, calibrated on synthetic simulator transitions, step body state forward from muscle activations or joint commands after a short warm start. The intrinsic body geometry determines multi-second stability (Fig.~\ref{fig:postactuator}b). During 10-s Boyle rollouts, the unconstrained 49-node Cartesian predictor expands the contour length from 1.00~mm to 15.2--100.3~mm, while the intrinsic segment-angle predictor maintains the 1.00~mm contour length in different media. In intrinsic coordinates for the 279-neuron modWorm (48 muscles), solver-free rollouts complete all 96 six-second episodes of the held-out water, viscous, viscoelastic-gel and agar media (56,112 solver-free steps). Recorded worms slow from $0.327$~BL\,s$^{-1}$ in water to $0.147$~BL\,s$^{-1}$ on agar, while deepening their curvature from $2.58$ to $4.42$~rad\,BL$^{-1}$. The native modWorm stalls on agar ($0.013$~BL\,s$^{-1}$) with flat curvature ($1.71$--$1.76$~rad\,BL$^{-1}$; Extended Data Table~\ref{tab:cross-species-squared}). Instead, the solver-free JEPA is able to reproduce the agar speed ($0.152$~BL\,s$^{-1}$) and three-second path length ($0.451$ versus $0.437$~BL) and deep agar bending ($4.00$~rad\,BL$^{-1}$; Fig.~\ref{fig:postactuator}a). Agar speed and curvature $W_1$ errors are reduced by 89\% and 85\%. On all four held-out media, the seven-trait mean squared ratio remains below one ($\overline{R}_e^{(2)}=0.224$--$0.718$, $Z_e^{(2)}=0.170$--$0.256$, compared to $1.188$--$2.131$ natively; Fig.~\ref{fig:postactuator}c).

We applied the same solver-free readout formulation to legged walking in FlyGym and articulated fish swimming. With 42 leg-joint commands after a single 5-ms MuJoCo warm-start step, the solver-free models perform two-second rollouts on unseen low- and high-friction substrates. JEPA tracks the MuJoCo center of mass within 0.99~mm on smooth glass (six feet, 1.00~mm) and 2.50~mm on firm ground, which is 30--40\% below TEN (Extended Data Table~\ref{tab:post-actuator-rollouts} and Supplementary Table~\ref{supp-tab:fly-postactuator-and-perturbations}). When directly compared to four flies ($16.85\pm4.18$~TL\,s$^{-1}$) anchored to the native $\mu=1.25$ walking, the solver-free TEN and JEPA are faster than the native MuJoCo on unseen smooth glass ($8.84$ and $8.39$ versus $6.57$~TL\,s$^{-1}$) and maintain $R_{e,k}^{(2)}<1$ on four of the six walking traits ($Z_e^{(2)}=0.853$ and $0.875$; Fig.~\ref{fig:postactuator}d and Supplementary Fig.~\ref{supp-fig:fly-mujoco-3d}). On unseen firm ground ($\mu=2.0$), TEN achieves $10.77$~TL\,s$^{-1}$ (compared to $7.36$~TL\,s$^{-1}$ native) with a $0.609$ tripod index. Squared propulsion errors are reduced by a factor of two ($R_{e,k}^{(2)}=0.442$--$0.581$), and the mean squared error of the same-substrate six-trait rollout is reduced by 64\% (Extended Data Table~\ref{tab:cross-species-squared} and Supplementary Table~\ref{supp-tab:fly-postactuator-and-perturbations}). Jointly predicting hydrodynamic loads and body velocity for the articulated fish increases the number of successful 2.4-s rollout completions from 94/216 (with only force injection) to 216/216 across six fluid regimes (Supplementary Table~\ref{supp-tab:additional-coverage}).

When combined with the biophysical 136-neuron BAAIWorm circuit (23,848 compartments, 96 muscles), solver-free muscle-driven readouts complete all 40 rollouts and avoid the 984-vertex finite-element solver after initialization (Fig.~\ref{fig:postactuator}e--g). Compared to eight N2 recordings, solver-free TEN reduces planar head-path RMSE from $0.784$ to $0.744$~BL after a 0.1-s warm start and to $0.710$~BL with unseen $2\times$ stiff loading (0.2-s warm start). JEPA tracks the recorded lateral excursion ($0.148$ and $0.154$~BL versus $0.156$~BL recorded) and reduces the head zigzag amplitude by 28\% ($0.0723\to0.0520$~BL). In the case of unseen $2\times$ stiff loading (0.1-s warm start), both TEN and JEPA remain below unity ($R_{e,k}^{(2)}<1$) for all $7/7$ three-dimensional path and head-kinematics traits compared to the target-matched $1.0\times$ native finite elements ($\overline{R}_e^{(2)}=0.753$ and $0.740$; Extended Data Table~\ref{tab:cross-species-squared}). One-step JEPA takes 14.29~s to complete each 1.5-s trajectory, running $1.30\times$ faster than the same-GPU C++ finite elements (18.58~s), $1.76\times$ faster than the reference C++ finite elements (25.20~s) and $21.0\times$ faster than coupled finite elements with remote procedure calls (300.4~s; Extended Data Table~\ref{tab:post-actuator-rollouts}).

\section{Discussion}

The learned environmental operators are more similar to the recorded worms and flies on unseen media than the unmodified simulators are in their native baselines, as the fixed analytical formulas are biased (Extended Data Fig.~\ref{fig:environmentalresponse}, Fig.~\ref{fig:postactuator}c,d and Extended Data Table~\ref{tab:cross-species-squared}). The prewritten drag and contact equations are committed to a single functional form, and thus scalar tuning cannot correct for structural mismatch when animals are in viscous fluids, viscoelastic gels or compliant substrates. Joint multimodal training on interactive physics, 3D CFD fields and recorded animal kinematics removes the fixed functional form constraint. Future-latent prediction in JEPA also preserves inter-trajectory variance and curvature scaling for unseen viscosities. In the course of solver-free rollouts, the intrinsic body coordinates preserve the body length while removing the overhead associated with the finite element and cross-process solver in 279-neuron modWorm and 136-neuron BAAIWorm (Fig.~\ref{fig:postactuator}e--g).

By decoupling the mechanical and sensory physics from the host codebases, we are able to implement comparative biomechanics and circuit perturbations in different engines. The same set of operators for tangential contact and mechanosensation is used across NeuroMechFly, flybody and the connectome-constrained MaleCNS fly, but each simulator has its own morphology and controllers (Figs.~\ref{fig:feedbackuse}d--g and~\ref{fig:reusecomposition}d). In Boyle and FlyGym, the neuromuscular dynamics that are medium-dependent can be decoupled from the sensory gating by changing the drag law, the granular micro-pillar forces, or individual odor and contact channels while holding neural circuits fixed (Figs.~\ref{fig:neuralapplication} and~\ref{fig:feedbackuse}a--c).

In comparison to hybrid PDE solvers and standalone continuum surrogates \citep{learned_discretization,solverintheloop,method_meshgraphnets}, the use of a learned environment in the active biomechanical loop requires two numerical precautions. First, learned forces should be evaluated at internal integrator substeps to avoid a refresh lag (Fig.~\ref{fig:replacement}b,c). Second, the body motion should be evolved in the intrinsic coordinates to ensure the conservation of the contour length during the multi-second rollout (Fig.~\ref{fig:postactuator}b). The combination of analytical pass-through controls, zero-feedback baselines, quaternion symmetry and power dissipation checks (Supplementary Fig.~\ref{supp-fig:reliability} and Table~\ref{supp-tab:canonical-saved}) and multi-trait biological recordings can be used to distinguish interface lag from numerical drift and physical mismatch.

\paragraph{Future directions.} Synchronized high-speed pose tracking combined with direct substrate force sensing could replace the synthetic force supervision and allow for direct fitting of natural media such as agar gels and granular soils. To handle substrates with permanent deformation or fluids with persistent wakes, we need recurrent or state-space memory in the operator backbone since the instantaneous body state alone is not sufficient to determine environmental reaction forces. In addition, imposing rotational equivariance and dissipation constraints on the operator architecture should also stabilize three-dimensional flight and fast maneuvers.

\section{Methods}
\subsection{Platform interface, host simulators and coupling modes}

Across all six animal simulation systems, each environmental task $j$ is served through a typed platform module of the form
\begin{equation}
\widehat{y}_t^{(j)}=D_j\!\left(F_\theta\!\left(A_j(x_t^{(j)},e_t^{(j)},G_t^{(j)})\right)\right),
\end{equation}
where $x_t$ is the physical body state, $e_t$ are the continuous environmental parameters and $G_t$ is the spatial geometry and support. Task-specific input and output adapters $A_j$ and $D_j$ ensure that physical units, coordinate frames and spatial supports are preserved around a shared neural operator backbone $F_\theta$ (or with separate parameters in the single task baselines; geometric equivariance is still an architectural choice, as in atomistic force fields \citep{method_mace}). In the solver-synchronous feedback loop, $\widehat{y}_t$ is fed into the mechanical or sensory callback of the animal simulator at the internal solver stages, while the unchanged neural, controller and body integrators advance state to the next exchange point. Each host system uses its native physical interface: BAAIWorm uses surface loading and NEURON circuit dynamics \citep{baai,neuron}; modWorm uses 24-segment resistive loading \citep{modworm}; Boyle uses static drag coefficients or 48-segment dynamic forces \citep{boyle2012}; flybody uses wing aerodynamic wrenches \citep{flybody}; the dm\_control articulated fish uses 13-component generalized hydrodynamic forces \citep{dmcontrol_software,mujoco}; and FlyGym and the MaleCNS constrained fly embodiment use 36-site leg contact and four-channel odor observation with native MuJoCo ground contact and adhesion \citep{nmf,malecns_paper}.

In solver-free rollouts, the host physics or finite element body integrator is disconnected after a short warm start (of $1$ step or a short causal history). Neural circuits and motor controllers continue to issue step-wise muscle activations or joint commands. Standardized linear ridge readouts on frozen GeoTransolver TEN and JEPA backbones advance environmental loads and intrinsic body-state increments regularized to the training support. Different state parameterizations are used for each body: center of mass pose and 24 segment angles in modWorm, intrinsic segment angles versus 49-node Cartesian coordinates in Boyle, body frame 17 point center line and head coordinates in BAAIWorm, center of mass pose and six foot positions in FlyGym, and generalized velocity increments in the articulated fish and flight benchmarks (Supplementary Section~\ref{supp-sec:post-actuator-heldout}).

Controlled channel perturbations isolate downstream sensorimotor recruitment while body mechanics are held constant. For the articulated fish, the five channels of fluid regime descriptors, which are input to the fixed world model, are permuted or held constant, but the physical medium (MuJoCo), body, and controller are kept the same. In BAAIWorm, the chemosensory concentration profiles entering the neural--muscle--body loop are permuted between four different medium--target combinations. In FlyGym and MaleCNS, the zero-contact baselines zero out the contact-observation vector while maintaining positive log-transformed odor concentrations (i.e., zero log-concentration is equivalent to unit concentration). Analytical pass-through controls pass through the prewritten output of each simulator directly to the platform adapter to verify the numerical equivalence.

\subsection{Multimodal operator backbones and progressive training}

We use three families of neural operators as the common backbone $F_\theta$: X-MeshGraphNet with layer normalization on message passing graphs \citep{method_meshgraphnets,method_graphnets,xmgn,method_layernorm}, GeoTransolver with physics attention on irregular geometries \citep{method_transolver,geo}, and multi-scale decomposable DoMINO operators \citep{domino}. All three are initialized with pretrained aerodynamic CFD surrogates \citep{method_benchmark_cfd} prior to joint multitask adaptation \citep{method_multitask}. Spatial coordinates are centered and scaled by bounding-box size (factor $4.8$) on symmetric six-nearest-neighbor graphs with self-loops. Input features are normalized by the mean and standard deviation of the training split ($10^{-6}$ floor), and output features are normalized by the RMS of the training split ($10^{-12}$ active-channel floor). Task adapter dimensions for the five core interactive physics tasks are shown in Extended Data Table~\ref{tab:feedback-shapes}.

Implementations are in PyTorch, PyTorch Geometric, NumPy, SciPy and Matplotlib \citep{method_torch,method_pyg,method_numpy,method_scipy,method_matplotlib}. Progressive adaptation uses four different designs (Extended Data Table~\ref{tab:training-designs}) each trained for 15,000 AdamW updates \citep{method_adamw} (100 warmup steps linearly increasing and single-cycle cosine decay \citep{method_cosine}) at the backbone learning rate $2\times10^{-5}$ and adapter learning rate $10^{-4}$. Five-task (5-task) physics adaptation uses three seeds per architecture, with round-robin task sampling (batch size 32 for X-MeshGraphNet, eight for GeoTransolver and logical batch eight with microbatch one for DoMINO). Ten-task multimodal training (TEN) initializes from the 5-task checkpoint and evenly splits the updates into thirds between the five interactive physics tasks (batch eight), four recorded animal-motion tasks (batch eight) and one 3D CFD field task (batch two, microbatch two), with adapter weight decay $10^{-4}$, cosine floor $0.03$ and gradient-norm clipping at $10$ \citep{method_clip}.

Joint-embedding predictive adaptation (JEPA) starts from the TEN checkpoint and adds future-latent prediction on recorded-motion batches following the joint-embedding predictive principle \citep{method_ijepa,method_vjepa2}; interactive physics and CFD batches keep their physical regression losses. An online encoder maps observed history to element latents $z_i$, while an exponential-moving-average target encoder (initial momentum $0.996$ cosine-annealed toward $1$, stop-gradient $\operatorname{sg}$) encodes future observations in the same coordinate gauge. A learned predictor $p_\phi$ (learning rate $10^{-4}$) then minimizes
\begin{align}
\mathcal L_{\mathrm{latent}} &=\frac{1}{|V|d}\sum_{i\in V}
\left\|\mathrm{LN}(p_\phi(z_i))-\operatorname{sg}\bigl(\mathrm{LN}(\bar z_i)\bigr)\right\|_2^2,\\
\mathcal L_{\mathrm{spread}} &=\frac{1}{d}\sum_j
\max\!\left(0,0.1-\sqrt{\operatorname{Var}_{i\in V}(z_{ij})+10^{-4}}\right),\\
\mathcal L_{\mathrm{motion}} &=\mathcal L_{\mathrm{observed}}+
\mathcal L_{\mathrm{latent}}+0.1\mathcal L_{\mathrm{spread}},
\end{align}
where $V$ are valid observed elements of dimension $d$ with layer normalization $\mathrm{LN}$ and population variance $\operatorname{Var}$. Every 1,000 updates, we evaluate the checkpoints on the trajectory-split validation sets by taking the average of the initial error normalized validation loss over task families, and freeze all parameters for closed-loop testing (Supplementary Table~\ref{supp-tab:canonical-saved}).

\subsection{Datasets, cross-simulator transfer and perturbation protocols}

Source trajectories are split prior to frame sampling to prevent temporal leakage \citep{method_leakage,method_selectionbias}. Pre-written simulators or analytical physics are used to supervise the five interactive tasks. Training split sizes are 4,320 worm frames (eight trajectories), 16,560 flight frames (eight trajectories), 7,200 fish frames (18 trajectories) and 12,000 frames (four trajectories) per walking sensory channel, and validation split sizes are 1,080 (two), 4,140 (two), 2,400 (six) and 6,000 (two) frames. Future kinematic increments are used to supervise the four motion heads: Pidde worm tangent angles, Zhao worm centerlines, Stupski flight trajectories and larval-fish midlines \citep{pidde,zhao,stupski,fishdata}, and numerical wind-history fields from Houle to supervise the 3D CFD objective \citep{houle} (Supplementary Table~\ref{supp-tab:upstream-access}). The closed-loop rollouts are tested on experimental animal recordings held out from all platform training: OWMD wild-type N2 recordings \citep{tierpsy,yemini2013} (nine N2 recordings with 72 three-second windows with 31 valid endpoints for modWorm, plus eight N2 recordings with 64 head-trajectory windows for BAAIWorm), Ji pre-illumination dextran viscosity cohorts at 10, 120 and 5,400~mPa\,s ($n=135$, $102$ and $129$ segments) \citep{ji}, Shen aqueous-buffer and wet-agar worm benchmarks ($n=23$ N2 animals) \citep{shen2012_wet_surfaces}, Pratt four-animal treadmill fly walking (26 windows) \citep{pratt} and Hellekes 3D flight trajectories (\href{https://doi.org/10.5281/zenodo.29193}{Zenodo 29193}).

Animal controllers are held constant for all platform scaling and sensorimotor protocols. To train the medium-coverage Boyle scaling, we use a static log-drag adapter on the frozen GeoTransolver TEN backbone for 500 AdamW updates (learning rate $10^{-3}$, weight decay $10^{-4}$) for drag-interpolation indices $m\in[0,1]$ (log-linear interpolation between aqueous swimming for $m=0$ and agar crawling for $m=1$). Seven training media $\{0,0.125,0.375,0.5,0.625,0.875,1\}$ are compared to three media with the same normalization and tested on unseen media $\{0.2,0.25,0.75,0.8\}$ for 60~s (Supplementary Table~\ref{supp-tab:four-conditions}). For the cross-simulator tangential contact transfer, we fit a rank-eight low-rank adaptation \citep{method_lora} of X-MeshGraphNet on NeuroMechFly and deploy it unchanged in NeuroMechFly and flybody for 288 scheduled rollouts (six coupling conditions, 300-Hz gait observers over 0.5--1.5~s) and measure closed-loop completion and gait correspondence with 19 kinematic observers (Supplementary Table~\ref{supp-tab:reciprocal-all}). Fish generalization tests include six unseen initializations with density multipliers $\{0.5,1.5\}$, viscosity $0.01$ and flows $\{-0.1,0.2\}$ outside of the training settings (density $\{1,2\}$, viscosity $\{0,0.02\}$, flow $\{0,0.1\}$). In MaleCNS, a zero-shot 5-task GeoTransolver contact deployment is tested for 2-s episodes (friction multiplier $0.5$, 10-ms updates) against the native, analytical pass-through and zero-contact baselines, as well as a 432-run factorial matrix of training regime, friction schedule, neural initialization and update interval (Supplementary Table~\ref{supp-tab:male-stage-real}).

Boyle neuromuscular circuit ablations (48 segments, 49 rods, twelve motor units) are tested with intact, ventral-reset, contralateral GABAergic-off and combined perturbations (stretch-receptor gain $0.65\to0$ and receptive-range $6\to1$ motor-unit ablations) on water, agar, held-out drag settings, and dynamic 48-segment force heads (including wet-granular micro-pillar patches). Neural and muscle states are recorded at 1~kHz for 10~s (10,000 steps), while body geometry is recorded at 25~Hz (251 frames). Whole-body drag constants $(3.3\times10^{-6},5.2\times10^{-6})/98$~kg\,s$^{-1}$ in water and $(3.2\times10^{-3},128\times10^{-3})/98$~kg\,s$^{-1}$ on agar feed into the implicit body solver, with environment-by-intervention contrasts defined as
\begin{equation}
I_f=\bigl[f(\mathrm{perturbed},B)-f(\mathrm{normal},B)\bigr]
-\bigl[f(\mathrm{perturbed},A)-f(\mathrm{normal},A)\bigr].
\end{equation}
Physical consistency is verified for 108 fish poses (36 conditions $\times$ frames 1, 37 and 75) for training-RMS-normalized force differences between equivalent root quaternions $q$ and $-q$ at a $10^{-4}$ tolerance. Conditional relative-flow power $P=Q^T\dot q-Q_{1:3}^T w$ for the three translational and ten rotational generalized forces is also calculated for these poses.

\subsection{Kinematic observers, baseline-anchored metrics and statistical analysis}

Simulated and recorded trajectories are observed by identical kinematic observers that preserve initial posture, training seed, time window and animal recording as separate sampling levels \citep{method_pseudorep}. Worm observers extract 49-point midlines in body lengths (BL) to compute centroid speed, path length, 0.2-s lagged displacement variance, midline curvature, anterior/midbody/posterior bend variability, turning rate and six-mode eigenworm projections \citep{method_eigenworms} using the missing frame mask of each reference window prior to aggregating within recording. In the case of BAAIWorm, the 3D mesh anterior head landmark projected on the horizontal plane, as well as the tracked coordinates of the head of N2, are translated to the initial head position, aligned to the initial tail-to-head axis, rescaled by the body length, and scored at the recorded time points over 0--1.4~s (Supplementary Section~\ref{supp-sec:baai-real-head-paths}). For the walking fly observers, the coordinates of the feet are mapped to coxa-based thorax lengths (TL) at 300~Hz, and stance is classified from the smoothed negative fore--aft velocity of the feet to quantify fore--aft excursion, speed variance, front co-stance and alternating tripod occupation (LF--RM--LH or RF--LM--RH) \citep{deangelis_fly_walk_paper}. Comparisons are made between models of the same seed, initial posture, friction, odor side, and window, for four treadmill flies (Supplementary Section~\ref{supp-sec:walking-stage-pairs}).

For a given simulator case $p$ in the environment model $a$ and the feature observer $f_k$ on valid recordings $\mathcal R_k$ (i.e., aggregating the windows for each recorded animal first for walking), the real-reference gap and the within-pair change with respect to the comparator $c$ (i.e., native physics or a previous training regime) are
\begin{equation}
g_{a,p,k}=\operatorname{median}_{r\in\mathcal R_k}
\left|f_k(z_{a,p})-f_k(z_r)\right|,\qquad
\Delta_{p,k}^{(c)}=g_{\mathrm{adapted},p,k}-g_{c,p,k},
\label{eq:gap}
\end{equation}
where $\Delta<0$ indicates closer correspondence with recorded animals. Spatial patch and temporal viscosity-switch diagnostics evaluate $|(f_{\mathrm{perturbed}}-f_{\mathrm{uniform}})_{\mathrm{learned}}-(f_{\mathrm{perturbed}}-f_{\mathrm{uniform}})_{\mathrm{native}}|$.

The linear feature discrepancies $D_{e,k}$ and the median squared discrepancies $D_{e,k}^{(2)}=\operatorname{median}_{r\in\mathcal R_k}(f_k(z_{a,p})-f_k(z_r))^{2}$ (or pointwise trajectory MSE for spatial head paths) are normalized by the error of the matched-posture unmodified native baseline $D_{0,k}^H>0$ as follows:
\begin{equation}
R_{e,k}=\frac{D_{e,k}}{D_{0,k}^{H}},\quad
R_{e,k}^{(2)}=\frac{D_{e,k}^{(2)}}{D_{0,k}^{H,(2)}},\quad
\overline{R}_{e}^{(2)}=\frac{1}{K}\sum_{k=1}^{K}R_{e,k}^{(2)},\quad
Z_{e}^{(2)}=\frac{\sum_{k=1}^{K}D_{e,k}^{(2)}/\sigma_{\mathrm{real},0,k}^{2}}{\sum_{k=1}^{K}D_{0,k}^{H,(2)}/\sigma_{\mathrm{real},0,k}^{2}},
\end{equation}
where $\sigma_{\mathrm{real},0,k}^{2}$ denotes the baseline inter-recording variance of feature $k$. In addition to the empirical distribution distances based on the Wasserstein-1 ($W_1$) metric, we also compute the reference-interval coverage (fraction of trajectory-recording pairs within the recorded 5th--95th percentile range), the ratio of simulated-to-recorded variances ($n-1$ in the denominator), the animal-SD-standardized walking distances and 95\% percentile intervals (2.5th--97.5th percentiles) using 2,000 crossed bootstrap resamples of simulated initializations and recording identifiers \citep{method_bootstrap} for 1-s, 3-s and full-recording horizons.

\section*{Data and code availability}
We share environment feedback and observation adapters, training and evaluation code, trained model parameters and configurations, and source data for figures. Permanent public accessions will be assigned upon publication. Upstream simulator and dataset publications and repository accessions are listed in Supplementary Methods (Supplementary Table~\ref{supp-tab:comprehensive-data-sources}). Repository documentation provides a mapping of each reported figure and table to the source data, kinematic observer, model parameters and execution settings.

\section*{Acknowledgements}
The author thanks Lei Ma (Peking University and Beijing Academy of Artificial Intelligence, BAAI) for his helpful discussions and support during this research.

\begingroup\small

\endgroup

\clearpage
\section*{Extended Data}
\setcounter{topnumber}{4}\setcounter{bottomnumber}{4}\setcounter{totalnumber}{6}\renewcommand{\floatpagefraction}{0.65}\raggedbottom
\makeatletter\setlength{\@fptop}{0pt}\setlength{\@fpsep}{10pt}\setlength{\@fpbot}{0pt plus 1fil}\makeatother
\setcounter{figure}{0}
\renewcommand{\figurename}{Extended Data Fig.}
\renewcommand{\thefigure}{\arabic{figure}}
\setcounter{table}{0}
\renewcommand{\tablename}{Extended Data Table}
\renewcommand{\thetable}{\arabic{table}}

\begin{figure}[!htb]\centering\includegraphics[width=0.88\textwidth]{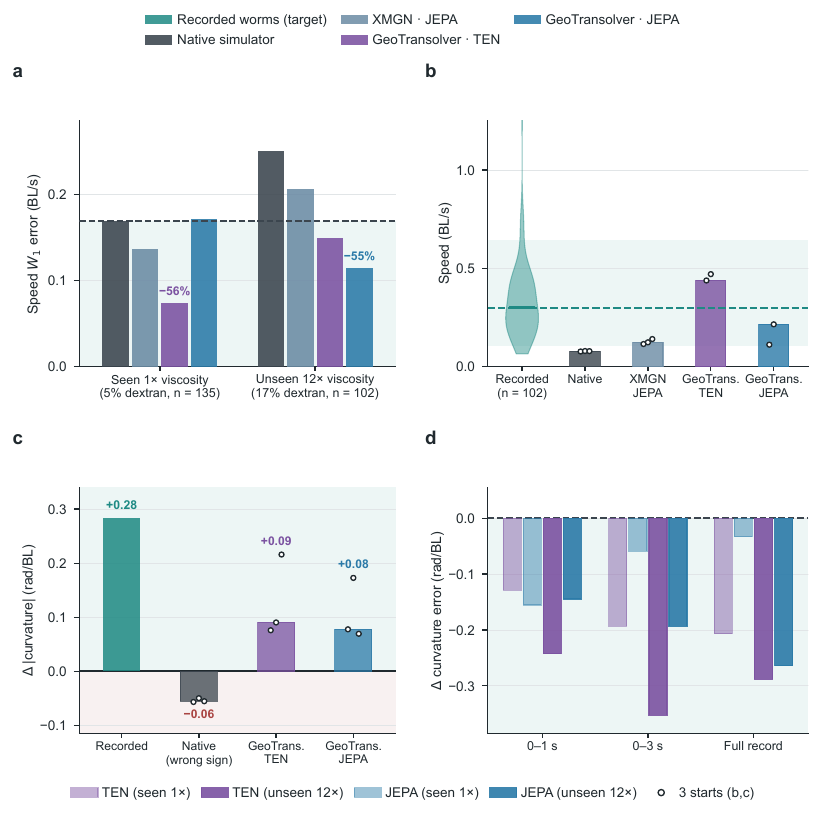}\captionsetup{font=footnotesize,skip=4pt}
\caption{\textbf{Viscosity-conditioned world models generalize to unseen $12\times$ viscosity closer to recorded worms than native drag.} \textbf{a}, Speed distributional Wasserstein-1 ($W_1$) error relative to recorded worms at seen $1\times$ viscosity (5\% dextran, $n=135$) and unseen $12\times$ viscosity (17\% dextran, $n=102$; lower is better). The dashed line and shaded region correspond to the native $1\times$ baseline of 0.169~BL\,s$^{-1}$ (Extended Data Table~\ref{tab:environment-distributions}). \textbf{b}, Three-second speed of unseen $12\times$ viscosity for recorded worms (violin plot with dashed line at the recorded median of 0.30~BL\,s$^{-1}$ and shaded 5--95\% range) compared to medians and individual trajectories of native drag, X-MeshGraphNet JEPA, GeoTransolver TEN and JEPA for three initial postures. \textbf{c}, Viscosity-induced curvature deepening ($12\times$ minus $1\times$). GeoTransolver TEN and JEPA reproduce the positive recorded bending increase across all three initial postures, while native drag shifts backward. \textbf{d}, Paired curvature-error changes relative to native drag across 0--1~s, 0--3~s and full recording windows at seen $1\times$ and unseen $12\times$ viscosity. The dashed line at 0 marks the native simulator baseline; all 12 GeoTransolver bars lie below zero, indicating closer agreement with recorded worms (full six-model horizon matrices appear in Supplementary Table~\ref{supp-tab:environment-window-sensitivity}).}
\label{fig:environmentalresponse}
\end{figure}

\begin{figure}[!htb]
\centering
\includegraphics[width=\textwidth,height=6.8in,keepaspectratio,trim=0bp 480bp 0bp 0bp,clip]{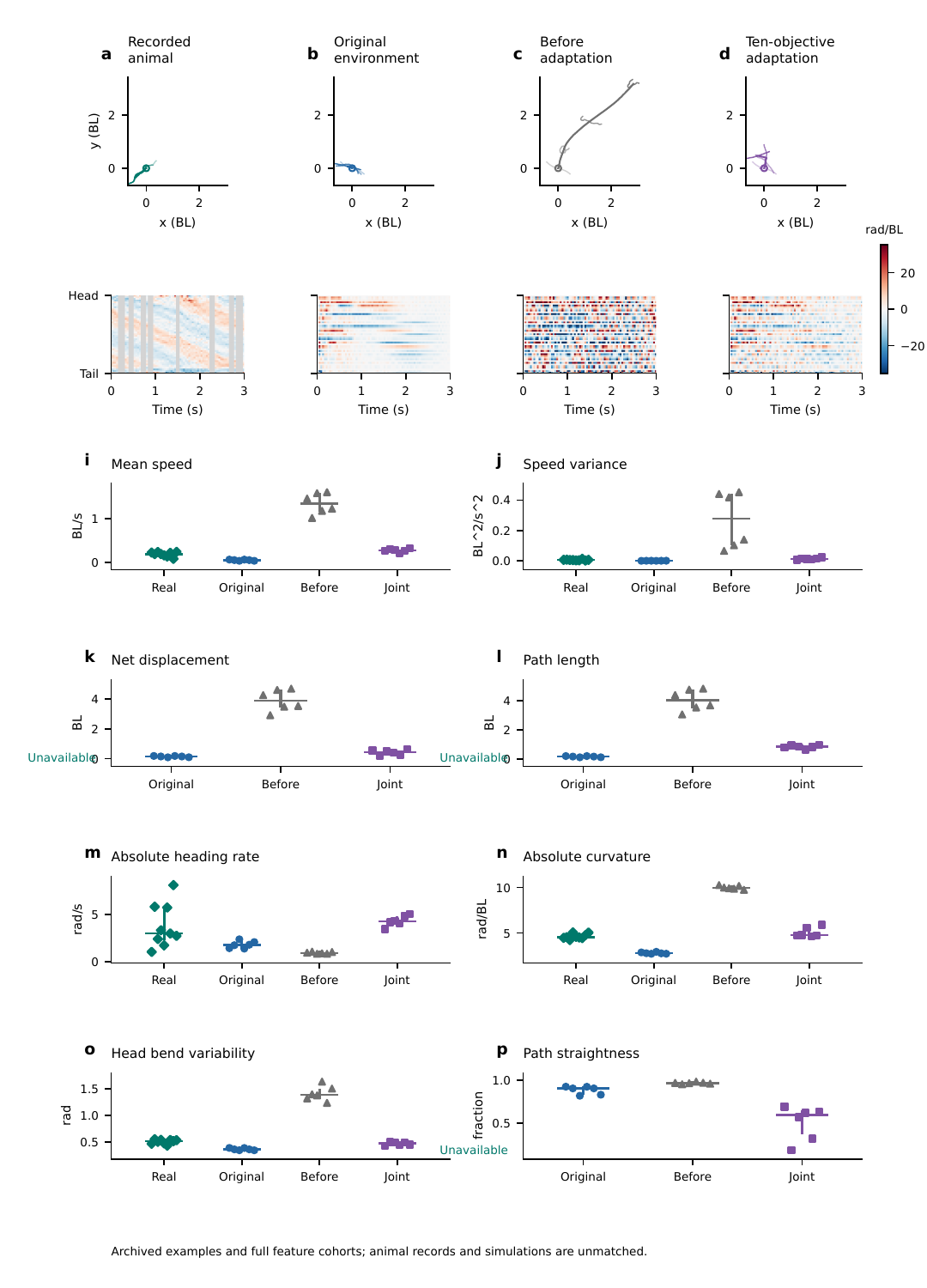}
\caption{\textbf{Qualitative worm paths and body curvature under alternative environmental models.} Columns correspond to the real animal, the native simulator, the task-initialized GeoTransolver, and the 10-task GeoTransolver. Paths and postures are aligned in physical space and have the same aspect ratio. Open circles are the path start points. Curvature maps are plotted with the pooled 1st/99th-percentile symmetric display limit of $\pm$35.27~rad/BL. Gray cells indicate missing data. Saturation is only applied to the display. BL is body length.}
\label{fig:figS_detail_fig3_worm_behavior}
\end{figure}
\begin{figure}[!htb]
\centering
\includegraphics[width=\textwidth,height=6.8in,keepaspectratio,trim=0bp 480bp 0bp 0bp,clip]{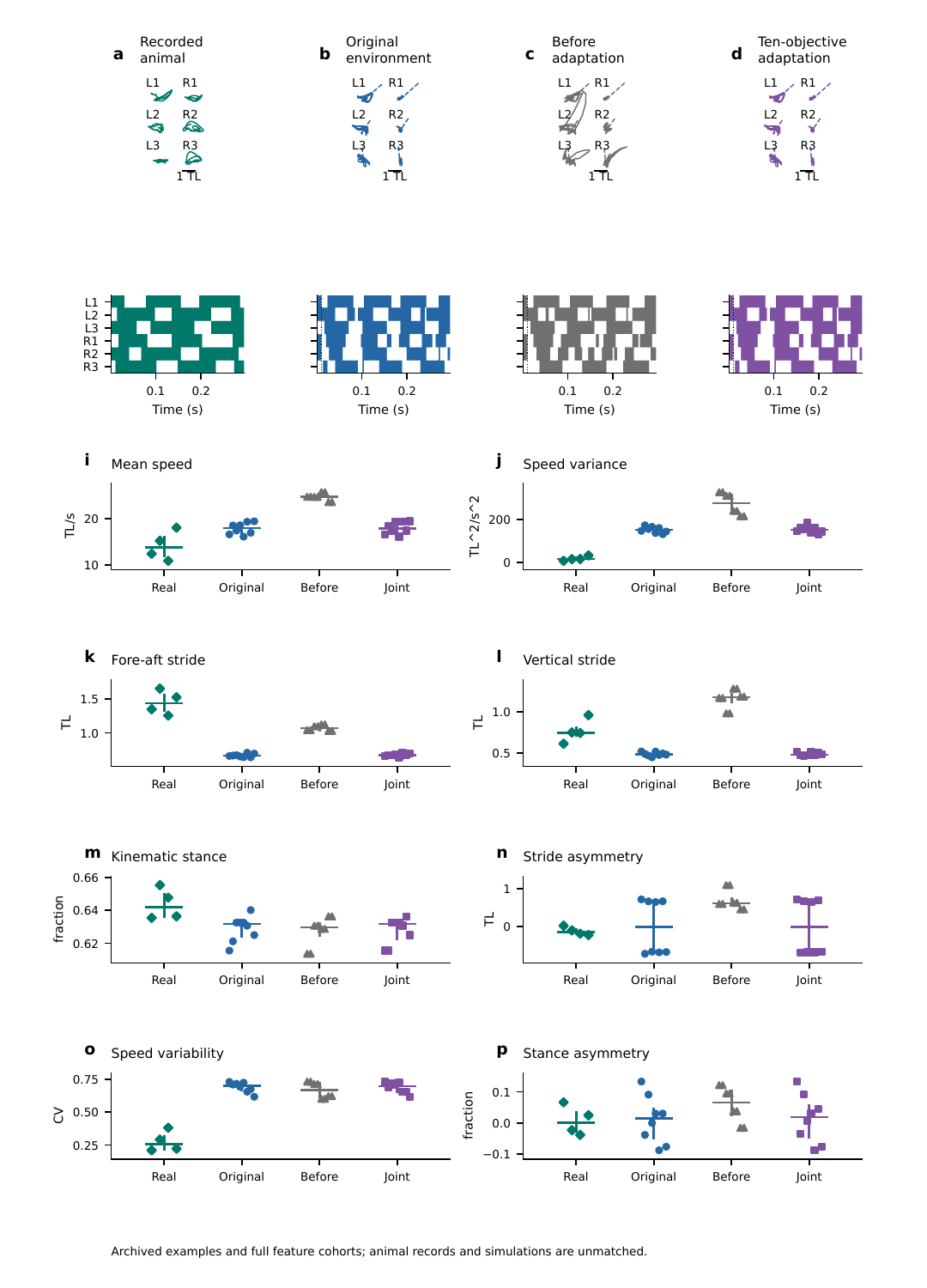}
\caption{\textbf{Qualitative leg paths and stance sequences during recorded and simulated fly walking.} Columns show the recorded animal, the native simulator, the task-initialized GeoTransolver, and the 10-task GeoTransolver. Six sagittal leg paths have the same physical aspect ratio and axis limits, offset by temporal medians for clarity (dashed segments indicate initial transitions). Colored raster cells indicate kinematic stance phases (negative five-frame-smoothed fore--aft velocity over 88 centered-difference samples; dotted lines indicate the first three samples). TL is the thorax length.}
\label{fig:figS_detail_fig4_walking_behavior}
\end{figure}
\begin{figure}[!htb]\centering\includegraphics[width=0.76\textwidth]{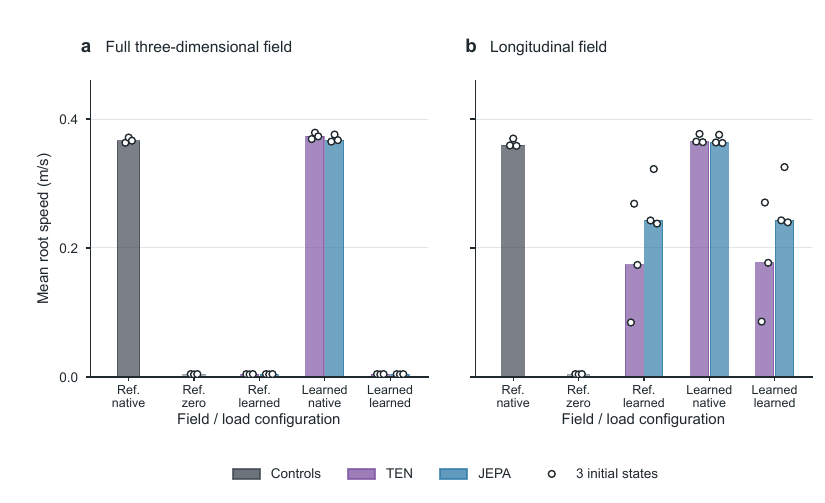}\captionsetup{font=footnotesize}
\caption{\textbf{Modular composition of predicted CFD flow fields with learned hydrodynamic loading in the articulated fish swimmer.} Grouped upright median columns and individual runs (circles, three initial states per condition) show the mean root speed for 2.4-s closed-loop rollouts in the full three-dimensional flow field (\textbf{a}) and the longitudinal ($x$-only) flow field projection (\textbf{b}). In each plot, we compare the reference and learned flow fields with either the native, zero, or learned hydrodynamic load.}
\label{fig:composition}
\end{figure}
\begin{figure}[!htb]
\centering
\includegraphics[width=\textwidth]{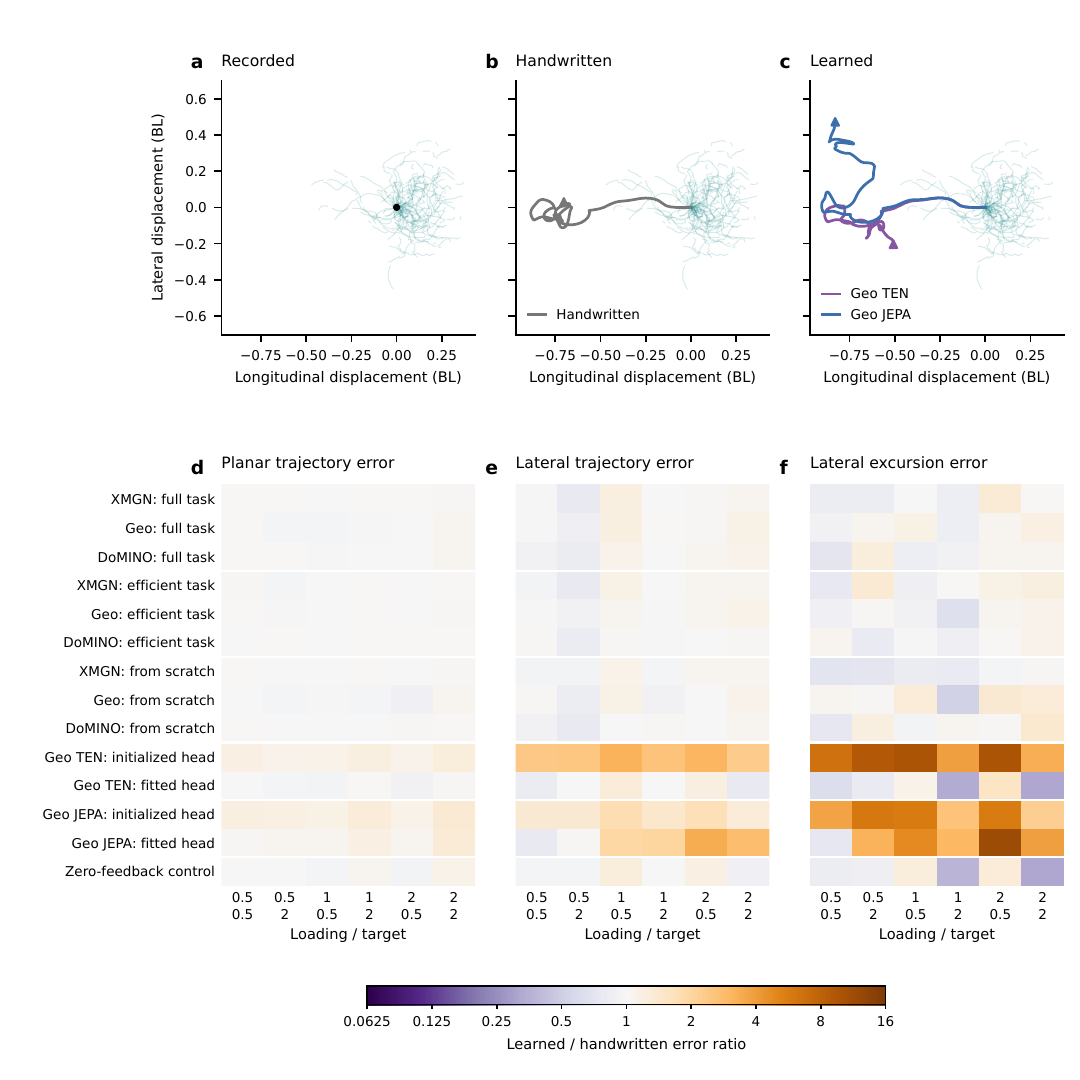}

\caption{\textbf{Recorded and simulated trajectories using the original BAAIWorm head-position readout.} \textbf{a}, Recorded head paths for 64 windows from eight N2-labelled recording sources. \textbf{b,c}, Overlaid native-simulator path (gray) or fitted BAAIWorm feedback heads on GeoTransolver TEN (purple) and JEPA (blue) backbones for the same recorded paths (teal). Simulated examples are with a loading multiplier of 1 and a target multiplier of 0.5. All paths are aligned to their initial head positions and tail-to-head directions on common axes in BL; the dot in \textbf{a} is the start and triangles are the simulated end points. Real tracking gaps are still visible, but simulated paths have 240-Hz observations for 1.4~s. \textbf{d--f}, Ratios of world-model to native-simulator real-reference error for all six loading--target conditions for the planar head trajectory, the lateral component of the trajectory, and the lateral excursion, respectively. The logarithmic color scale is such that purple is a smaller error, orange is a larger error, and white is a ratio of one. Each cell value is the median of the window medians over the recording, then the median over the recordings. Rows correspond to all 13 learned providers and the zero-feedback control. Geo is short for GeoTransolver and XMGN is short for X-MeshGraphNet. The horizontal axis labels are the loading in the first line and the target in the second line. Note that the early body-axis head displacement is common across feedback providers. The full task, efficient task, and from-scratch rows correspond to full adaptation, parameter-efficient adaptation, and random initialization training. The initialized and fitted heads have the same fixed backbone (TEN or JEPA).}

\label{fig:baai-real-head-paths}

\end{figure}

\begin{table}[!htb]
\centering
\caption{\textbf{Speed-distribution correspondence across baseline and unseen viscosity regimes over 0--3~s.} $R_{e,k}$ is the ratio of the discrepancy of each model to the matched-posture native $1\times$ (5\% dextran) baseline discrepancy; $W_1$ denotes the Wasserstein-1 distance in BL\,s$^{-1}$. The variance ratio is the ratio of the simulated inter-trajectory variance ($n=3$ initial postures) to the recorded inter-animal variance ($n=135$ and $102$ segments). Coverage is the fraction of trajectory-recording pairs within the recorded 5--95\% interval.}
\label{tab:environment-distributions}
\begingroup\fontsize{8}{9.6}\selectfont\setlength{\tabcolsep}{3.2pt}
\begin{tabular}{llrrrrrrrr}
\toprule
& & \multicolumn{4}{c}{Baseline $1\times$ viscosity (5\% dextran)} & \multicolumn{4}{c}{Unseen $12\times$ viscosity (17\% dextran)} \\
\cmidrule(lr){3-6}\cmidrule(lr){7-10}
Backbone & Adaptation & $R_{e,k}$ & $W_1$ & Var.\ ratio & Cov. & $R_{e,k}$ & $W_1$ & Var.\ ratio & Cov. \\
\midrule
GeoTransolver & 10-task (TEN) & 0.486 & 0.0738 & 0.0292 & 0.995 & 1.20 & 0.149 & 0.0798 & 0.964 \\
GeoTransolver & JEPA & 1.01 & 0.171 & 0.0109 & 0.104 & 0.739 & 0.114 & 0.339 & 0.993 \\
X-MeshGraphNet & 10-task (TEN) & 0.928 & 0.156 & 0.00500 & 0.104 & 1.31 & 0.219 & $3.72\times10^{-5}$ & 1.000 \\
X-MeshGraphNet & JEPA & 0.755 & 0.136 & 0.0836 & 0.677 & 1.24 & 0.206 & 0.00482 & 1.000 \\
DoMINO & 10-task (TEN) & 1.50 & 0.226 & 0.0406 & 0.0148 & 1.62 & 0.261 & 0.00203 & 0.0359 \\
DoMINO & JEPA & 1.31 & 0.213 & 0.00707 & 0.00988 & 1.72 & 0.269 & 0.00176 & 0.0196 \\
\bottomrule
\end{tabular}
\endgroup
\par\smallskip\noindent\footnotesize Native prewritten drag $W_1$: 0.169~BL\,s$^{-1}$ ($1\times$ baseline) and 0.251~BL\,s$^{-1}$ (unseen $12\times$ viscosity). Individual-posture ratios and curvature distributions appear in Supplementary Table~\ref{supp-tab:environment-full-distributions}.
\end{table}
\begin{table}[!htb]
\centering
\caption{\textbf{Multi-trait squared baseline-anchored correspondence with recorded worms and flies across unseen physical regimes.} For each simulation system, $K$ kinematic traits are compared to condition-matched animal recordings. $R_{e,k}^{(2)}=D_{e,k}^{(2)}/D_{0,k}^{H,(2)}$ normalizes the squared real-reference discrepancy of each trait in environment $e$ by the simulator's (unmodified) squared discrepancy in the baseline regime ($1\times$ water for modWorm, target-matched $1.0\times$ load for BAAIWorm and $\mu=1.25$ friction for FlyGym). Columns report a representative physical observable (recorded animal / same-condition native simulator / world model), the number of traits with $R_{e,k}^{(2)}<1$, and the $K$-trait mean squared ratio $\overline{R}_e^{(2)}$ of the same-condition native simulation compared to the world-model platform (lower is better; each row reduces the multi-trait squared error compared to the same-condition native simulation). Per-trait decompositions are shown in Supplementary Tables~\ref{supp-tab:squared-multifeature-permetric} and~\ref{supp-tab:squared-multifeature-composite}.}
\label{tab:cross-species-squared}
\begingroup\fontsize{7.3}{9.0}\selectfont\setlength{\tabcolsep}{2.4pt}
\begin{tabularx}{\textwidth}{@{}>{\raggedright\arraybackslash}p{0.215\textwidth}>{\raggedright\arraybackslash}p{0.225\textwidth}>{\raggedright\arraybackslash}Xrr@{}}
\toprule
System \& regime & World model \& coupling & Representative trait (Real / Native / WM) & $<1/K$ & $\overline{R}_e^{(2)}$ (Native $\to$ WM) \\
\midrule
modWorm feedback, $12\times$ fluid & Geo JEPA (live force callback) & Speed: $0.268 / 0.097 / 0.308$~BL\,s$^{-1}$ & $2/7$ & $2.68 \to 1.41$ \\
modWorm solver-free, $1\times$ water & Frozen Geo JEPA + ridge (0.3-s init) & Midbody SD: $2.29 / 1.06 / 1.98$~rad\,BL$^{-1}$ & $7/7$ & $1.00 \to 0.479$ \\
modWorm solver-free, $12\times$ fluid & Frozen Geo JEPA + ridge (0.3-s init) & Mean $|\kappa|$: $2.87 / 1.75 / 2.79$~rad\,BL$^{-1}$ & $5/7$ & $1.74 \to 0.718$ \\
modWorm solver-free, $20\times$ gel & Frozen Geo JEPA + ridge (0.3-s init) & Bend range: $1.95 / 1.15 / 1.99$~rad & $7/7$ & $1.19 \to 0.259$ \\
modWorm solver-free, $100\times$ agar & Frozen Geo JEPA + ridge (10-ms init) & Speed: $0.147 / 0.013 / 0.152$~BL\,s$^{-1}$ & $7/7$ & $2.13 \to 0.224$ \\
\midrule
BAAIWorm coupled FEM (6 conds.) & Geo TEN (live surface-force head) & Lat.\ exc.: $0.156 / 0.222 / 0.172$~BL & $5/7$ & $1.00 \to 0.885$ \\
BAAIWorm solver-free, $2\times$ load & Frozen Geo JEPA + ridge (0.1-s init) & Zigzag amp.: $0.037 / 0.072 / 0.058$~BL & $7/7$ & $1.00 \to 0.740$ \\
\midrule
FlyGym sensory walking (8 conds.) & XMGN / DoMINO / Geo (5-task) & Spd.\ var.\ gap: $0 / 43.8 / 31.2$--$37.9$ & $3/4$ & $1.00 \to 0.79$--$0.85$ \\
FlyGym solver-free, glass ($0.5$) & Frozen Geo TEN + ridge (5-ms init) & Speed: $16.85 / 6.57 / 8.84$~TL\,s$^{-1}$ & $4/6$ & $1.45 \to 1.21$ \\
FlyGym solver-free, firm ($2.0$) & Frozen Geo TEN + ridge (5-ms init) & Speed: $16.85 / 7.36 / 10.77$~TL\,s$^{-1}$ & $3/6$ & $14.25 \to 5.13$ \\
\bottomrule
\end{tabularx}
\endgroup
\end{table}
\begin{table}[!htb]
\centering
\caption{\textbf{Closed-loop completion, solver-tracking accuracy and execution speed of solver-free world-model rollouts.} Native body and physics-engine integrators are completely disabled after a brief warm-start state. Recorded-animal correspondence and multi-trait squared ratios are given in Extended Data Table~\ref{tab:cross-species-squared}. CoM is the center of mass. RPC is remote procedure call.}
\label{tab:post-actuator-rollouts}
\begingroup\fontsize{8}{9.6}\selectfont\setlength{\tabcolsep}{3pt}
\begin{tabularx}{\textwidth}{@{}p{0.18\textwidth}p{0.19\textwidth}p{0.19\textwidth}X@{}}
\toprule
System \& controller & Held-out media / substrates & Intrinsic state \& warm start & Closed-loop completion, solver fidelity \& runtime \\
\midrule
modWorm (279 neurons, 48 muscles) & Water ($1\times$), viscous ($12\times$), viscoelastic gel ($20\times$), agar-like ($100\times$) & CoM + 24 segment angles; 10-ms (1-step) or 0.3-s (30-step) & $96/96$ complete 6~s (56,112 solver-free steps). JEPA reproduces monotonic deceleration from water to agar ($0.140\to0.131\to0.124\to0.090$~BL\,s$^{-1}$ with 0.3-s warm start) and deeper bending in gel and agar ($3.65$--$3.90$ vs.\ $3.15$~rad\,BL$^{-1}$). \\
BAAIWorm (136 neurons, 23,848 compartments, 96 muscles) & Soft ($0.5\times$), baseline ($1.0\times$), stiff ($2.0\times$) loads & Body-frame 17-point centerline + head; 0.1-s (1-step) or 0.2-s (2-step) & $40/40$ complete 1.5~s with contour drift $<10^{-15}$. One-step JEPA requires 14.29~s per rollout versus 18.58~s for same-GPU C++ FEM ($1.30\times$), 25.20~s for reference C++ FEM ($1.76\times$) and 300.4~s for coupled FEM+RPC ($21.0\times$). \\
FlyGym walking (42 leg actuators) & Unseen smooth glass ($0.5$) and firm ground ($2.0$) & CoM pose + 6-foot positions; 5-ms (1-step) or 0.1-s (20-step) & All rollouts complete 2~s. One-step JEPA tracks MuJoCo CoM within 0.99~mm on smooth glass (six feet, 1.00~mm; attitude, 0.048~rad) and 2.50~mm on firm ground, moving walking speed toward recorded flies. \\
Articulated fish (PD/oscillator) & Six density, viscosity and flow regimes & Generalized velocity increments & $216/216$ combined rollouts complete 2.4~s across all six TEN and JEPA models (versus $94/216$ when injecting learned forces into the native integrator). \\
Boyle worm (12 bistable units, 96 muscles) & Water, agar and wet-granular micro-pillar patch & Intrinsic angles vs.\ 49-node Cartesian coordinates; 1- or 10-step & $24/24$ complete 10~s. Intrinsic segment angles conserve the 1.00~mm body contour length across media. Unconstrained Cartesian node prediction stretches the body to 15.2--100.3~mm. \\
\bottomrule
\end{tabularx}
\endgroup
\end{table}
\begin{table}[!htb]
\centering\small
\caption{\textbf{Input and output tensor supports for the five shared interactive physics tasks.} Environmental parameter channels are added to the input, along with the physical state and geometry. The output of the fish module is a single 13-component vector of generalized forces.}
\label{tab:feedback-shapes}
\begin{tabular}{lccc}
\toprule
Task & Physical input & Environmental output & Parameter channels\\
\midrule
Worm fluid / gel loading & $24\times8$ & $24\times3$ & 4\\
Fly wing aerodynamics & $2\times13$ & $2\times6$ & 4\\
Fish hydrodynamics & $5\times34$ & $13$ (global) & 5\\
Leg-contact sensing & $36\times18$ & $36\times3$ & 3\\
Odor plume sensing & $4\times6$ & $4\times2$ & 2\\
\bottomrule
\end{tabular}
\end{table}
\begin{table}[!htb]
\centering\small
\caption{\textbf{Progressive training regimes for the shared world-model environment platform.} Interactive regression is used to supervise the mechanical and sensory physics, and the multimodal objectives include the recorded animal kinematics and 3D flow fields.}
\label{tab:training-designs}
\begin{tabularx}{\textwidth}{@{}p{.24\textwidth}XX@{}}
\toprule
Training regime & Supervision targets & Role in platform learning\\
\midrule
Single-task fitting & Individual mechanical or sensory output & Fit an isolated physical interaction\\
Five-task adaptation (5-task) & Worm loading, fly aerodynamics, fish hydrodynamics, leg-contact and odor sensing & Share one multimodal operator backbone across species and modalities\\
Ten-task training (TEN) & Five interactive physics tasks, four recorded animal-motion datasets and one 3D CFD flow field & Ground shared representations in empirical kinematics and continuum fields\\
Joint-embedding adaptation (JEPA) & All ten output targets plus future-latent prediction on recorded-motion batches & Regularize latent dynamics for multi-step rollouts and unseen regimes\\
\bottomrule
\end{tabularx}
\end{table}
\end{document}